\documentclass[12pt]{article}
\usepackage[paperheight=9.44in,paperwidth=6.69in,left=1.85cm,right=1.8cm,bottom=2.5cm,top=3cm,twoside]{geometry}

\usepackage{authblk}
\usepackage{fancyhdr}
\usepackage{lastpage}
\usepackage{amsmath}
\usepackage{graphicx}
\usepackage{booktabs}
\usepackage{enumitem}
\usepackage{times}
\usepackage{titlesec}
\usepackage{multirow}
\usepackage{tabularx}
\usepackage{caption}
\usepackage{xurl}
\usepackage{hyperref}

\newcommand{\linia}{\noindent\rule{\linewidth}{0.25mm}\hrulefill}
\providecommand{\keywords}[1]{\textbf{\textit{Keywords --}} #1}

\titleformat*{\section}{\large\bfseries}
\titleformat*{\subsection}{\normalsize\bfseries}

\fancypagestyle{firststyle}{
	\fancyhf{}
	\fancyhead[CE,CO]{\upshape Zeszyty Naukowe WWSI, No 34, Vol. 20, 2026, pp. \thepage-\pageref{LastPage} \newline DOI: 10.26348/znwwsi.34.\thepage}
	\fancyfoot[L,R]{\footnotesize\bfseries Manuscript received November 9, 2026}
	\fancyfoot[LE,RO]{\thepage}
	
}

\title{\large \bfseries On the Geometry of Dimensionality Reduction}
\author{\normalsize Zenon Gniazdowski\thanks{E-mail: zgniazdowski@wwsi.edu.pl}}
\affil{\normalsize Warsaw School of Computer Science, Poland}
\date{\vspace{-5ex}}

\begin{document}
	
	\maketitle
	\thispagestyle{firststyle}
	
	\linia
	\begin{abstract}
		\noindent This article discusses two linear methods of dimensionality reduction. The first method is SVD, which applies to complete original random variables (attributes). The second method is PCA, which applies to the random components of these attributes. First, the PCA algorithm is discussed, along with criteria for selecting an appropriate number of principal components. Next, SVD is discussed. To this end, the concept of vector energy is introduced, the SVD algorithm is presented, and the matrices appearing in the fundamental SVD equation are interpreted. Next, possible criteria for dimensionality reduction in SVD were proposed and discussed. For both methods, examples of dimensionality reduction were presented, and the common elements of both methods were identified, as well as the key differences between them.
	\end{abstract}
	
	\section{Introduction}
	In multidimensional data analysis, a data space with too many dimensions can lead to various negative phenomena known as the ''curse of dimensionality.'' Without going into detail about this phenomenon, this article presents two linear methods for reducing the size of the data space while preserving most of the information contained in the data. This article will discuss singular value decomposition (SVD) and principal component analysis (PCA).
	The first of the methods discussed here applies to the full set of original data obtained from measurements. The second method applies only to the random components of that original data. Dimensionality reduction criteria are key to both methods. These criteria will also be discussed in detail. Examples of their use will also be presented.
	
	In essence, SVD is more general in nature than PCA. In this sense, PCA can be viewed as a special case of SVD. Furthermore, in the literature, SVD is typically described in the language of linear algebra in a more general way, without referring to a geometric interpretation of the information contained in the analyzed data.
	In the case of PCA, this geometric interpretation is more obvious. This article will also present an intuitive geometric interpretation of the SVD method and, more broadly, a geometric interpretation of dimensionality reduction based on the geometric interpretation of the matrices (or their products) appearing in the SVD equation.
	
	Finally, the order in which the two dimension-reduction methods are presented in this article warrants some explanation. Although SVD is a primary method relative to PCA, the author believes that it is easier to discuss both methods in the order from PCA to SVD. Therefore, this is the order in which the two methods are discussed in this article.
	
	\section{Preliminaries}
	This section will present selected concepts relevant to this article. It will discuss abbreviations and symbols, as well as elements of geometry in $R^N$. It will also describe elementary methods of data transformation, as well as coordinate system rotation.
	
	\subsection{Abbreviations and Symbols}
	Since certain symbolic notations will be repeated frequently later in this article--particularly in the section describing the data experiments--they will be defined here to improve clarity.
	
	The first group of symbols denotes different types of matrices. It is assumed that if a data matrix is denoted by the symbol ''prime'' ($^\prime$), then that matrix is described in a rotated coordinate system, other than the standard coordinate system. If this symbol is not present, the data matrix is described in the standard coordinate system:
	\begin{itemize}
		\item $A$ – a numerical matrix containing the original data. If the original data were measured on a nominal scale, then in matrix $A$ these data are encoded as numbers.
		\item $A^{\prime}$ – a matrix containing the data from matrix $A$, interpreted in a certain rotated coordinate system.
		\item $U(A)$ – a matrix obtained from $A^{\prime}$ by reducing the columns of matrix $A^{\prime}$ to unit length.
		\item $P$ – a matrix whose columns are the principal components.
	\end{itemize}
	The second group of symbols consists of symbols referring to different levels of dimensionality reduction:
	\begin{itemize}
		\item $N_{Full}$ – the number of columns in the matrix containing the data before dimensionality reduction.
		\item $N_{P}$ – the number of principal components that, after reduction, will account for most of the variance of each of the original random variables.
		\item $N_{Glob}$ – the number of columns after dimensionality reduction based on a global energy criterion. $N_{Glob}$ will be estimated for matrix $A^\prime$.
		\item $N_{Loc}$ – the number of columns in the reduced data matrix after dimensionality reduction based on a specific local energy criterion. $N_{Loc}$ will be estimated for matrix $A'$. In practice, instead of a general value for $N_{Loc}$, the following precisely defined values will be considered:
		\begin{itemize}
			\item $N_{Loc25}$ -- the number of columns in a reduced data matrix such that, after reduction, each row vector retains at least 25\% of its energy. At this energy level, the most reduced row vector retains at least half (50\%) of its length\footnote{This is an auxiliary criterion. It will be applied to matrix $A^\prime$ only for comparative purposes. It should be noted, however, that the criterion does not refer to the majority of the energy of the vector represented to the smallest degree, but only to the majority of its length.}. 
			\item $N_{Loc50}$ – the number of columns in the data matrix such that each row vector will retain the majority (at least 50\%) of its energy. This means that even the most reduced row vector will retain at least 70.7\% of its length.
			\item $N_{Loc64}$ – the number of columns in a reduced data matrix such that each row vector retains at least 64\% of its energy. This means that even the most reduced row vector retains at least 80\% of its length.
			\item $N_{Loc81}$ – the number of columns in the reduced data matrix such that each row vector retains at least 81\% of its energy. This means that even the most reduced row vector will retain at least 90\% of its length.
		\end{itemize}
	\end{itemize}
	
	\subsection{Attributes and Objects}
	Measurement data are presented in the form of rectangular tables containing real numbers arranged in $m$ rows and $n$ columns. In the language of linear algebra, we can say that the data is stored in an $m×n$ rectangular matrix. Each column in this matrix represents a single attribute, and each row represents a single object. A column is identified with a single attribute, whose $m$ values form a random variable. A single row can be viewed as points in a certain $n$-dimensional space.
	
	\subsection{Geometry in $R^{n}$}
	In n-dimensional Euclidean space, there are two points, x and y, described as n-element vectors:
	\begin{equation}
		\begin{matrix}x & = & {\left[x_{1},x_{2},\ldots ,x_{n}\right]}^{T},\\ y & = & {\left[y_{1},y_{2},\ldots ,y_{n}\right]}^{T}.\end{matrix}
	\end{equation}
	On the other hand, both the rows and columns of a data matrix can be interpreted geometrically as vectors, with all the geometric implications that entails. One can speak of their lengths, the angles between them, their orthogonality, etc. Therefore, it is necessary to define several basic geometric concepts, such as the scalar product and the norm \cite{Krejn1967}, and to present the Pythagorean theorem \cite{Conway2007a}. Since the components of vectors always refer to a coordinate system, and a coordinate system can be rotated, the change in vector coordinates resulting from the rotation of the coordinate system is also described.
	\subsubsection{The scalar product of two vectors}
	The dot product of two vectors $x$ and $y$ is defined as follows \cite{Krejn1967}:
	\begin{equation}
		x\cdot y=\sum_{i=1}^{n} x_{i}y_{i}.
	\end{equation}
	\subsubsection{Measuring the length of a vector – the Euclidean norm}
	The length of a vector x is measured using the Euclidean norm of the vector, which has the following properties \cite{Krejn1967}:
	\begin{enumerate}
		\item The norm is a non-negative number:
		\begin{equation}
			\left\lVert x\right\lVert \geq 0,\; \left\lVert x\right\lVert =0\iff {\forall }_{i}x_{i}=0.
		\end{equation}
		\item If the components of the vector $x$ are scaled by a factor of $\alpha$, then the length of the vector $x$ is scaled by a factor of $|\alpha|$:
		\begin{equation}
			\left\lVert \alpha x\right\lVert =\left|\alpha \right|\cdot \left\lVert x\right\lVert .
		\end{equation}
		\item The triangle inequality also holds. The length of the sum of two vectors does not exceed the sum of their lengths:
		\begin{equation}
			\left\lVert x+y\right\lVert \leq \left\lVert x\right\lVert +\left\lVert y\right\lVert .
		\end{equation}
	\end{enumerate}
	The Euclidean norm of a vector can be defined using the definition of the scalar product:
	\begin{equation}
		\left\lVert x\right\lVert =\sqrt{x\cdot x}=\sqrt{\sum x_{i}^{2}}.
	\end{equation}
	\subsubsection{Pythagorean Theorem}
	In $n$-dimensional space, there are two vectors  and  of nonzero length:
	\begin{equation}
		\left\lVert x\right\lVert \neq \left\lVert y\right\lVert \neq 0.
	\end{equation}
	The two vectors $x$ and $y$ are orthogonal to each other when their scalar product $x\cdot{y}=0$.
	If we consider $k$ vectors $x_{1}, x_{2}, \ldots, x_{k}$ in $n$-dimensional space that are orthogonal to one another, then the Pythagorean theorem can be written as the following identity \cite{Conway2007a}:
	\begin{equation}
		{\left\lVert x_{1}+x_{2}+\ldots +x_{k}\right\lVert }^{2}=\sum_{i=1}^{x} {\left\lVert x_{i}\right\lVert }^{2}.
	\end{equation}
	
	\subsubsection{Rotation of the coordinate system}
	Since dimensionality reduction will take place in the space of rotated row vectors, one of the important tasks is to describe the algorithm for rotating the coordinate system.
	For a given vector described in a certain initial coordinate system, one must find its representation in the rotated coordinate system.
	
	The initial coordinate system is described using unit vectors. The subsequent unit vectors will be the columns of the identity matrix $I$: 
	\begin{equation}
		I=\begin{pmatrix}1 & \cdots  & 0 \\ \vdots  & \ddots  & \vdots  \\ 0 & \cdots  & 1\end{pmatrix}.
	\end{equation}
	The coordinate system after rotation is also described by orthogonal unit vectors. The coordinates of these vectors are relative to the initial coordinate system, and each of them forms a column in the orthogonal matrix $V$:
	\begin{equation}
		\mathrm{V}=\begin{pmatrix}{\mathrm{v}}_{11} & \cdots  & {\mathrm{v}}_{1n} \\ \vdots  & \ddots  & \vdots  \\ {\mathrm{v}}_{n1} & \cdots  & {\mathrm{v}}_{nn}\end{pmatrix}.
	\end{equation}
	In the initial coordinate system, the coordinates of vector $p$ are:
	\begin{equation}
		p^{T}=\left[p_{1},p_{2},\ldots ,p_{n}\right].
	\end{equation}
	In a rotated coordinate system, vector $p$ becomes vector $q$ with unknown coordinates. Given matrix $V$, these coordinates can be estimated.
	
	The solution to the problem involves projecting the vector $p$ onto the axes of the final coordinate system $V$. This projection is equivalent to calculating the successive scalar products between the vector and each of the axes of the (new) coordinate system $V$:
	\begin{equation}
		\left[p_{1},\ldots ,p_{n}\right]\cdot \begin{pmatrix}v_{11} & \cdots  & v_{1n} \\ \vdots  & \ddots  & \vdots  \\ v_{n1} & \cdots  & v_{nn}\end{pmatrix}=\left[q_{1},\ldots ,q_{n}\right].
	\end{equation}
	The above equation can also be written in shorthand form:
	\begin{equation}
		q^{T}=p^{T}V.
	\end{equation}
	In practice, one would need to solve a more general problem, which involves finding the coordinates of a set of points in a rotated coordinate system. In this case, we are initially given a matrix $P$ that represents a set of points. Its rows contain the coordinates of the points, as described in the initial coordinate system. The problem now is to find a matrix $Q$ whose rows contain the coordinates of the same points in the final, rotated coordinate system.
	
	To find the matrix $Q$, all points in the set $P$ must be projected onto the axes of the coordinate system $v$V. Projecting the points onto the axes of the coordinate system $V$ is equivalent to multiplying the matrix $P$ by the matrix $V$:
	\begin{equation}
		Q=PV.
	\end{equation}
	As a result, the rows of the resulting matrix $Q$ contain the coordinates of successive points, expressed in the final coordinate system.
	
	\subsection{Vector energy}
	In this article, the concept of vector energy will be useful. Vector energy can be defined as the square of its Euclidean norm, that is, the square of the vector’s length. It is obvious that any orthogonal transformation of a vector does not change its energy. One can observe that the intuition behind vector energy is consistent with Parseval's theorem, which is well-known in signal theory \cite{Burrus2019}. On the other hand, since the energy of a vector is equal to the sum of the squares of the lengths of its components, and the components of the vector are also vectors, it follows that we can also speak of the energy of the vector’s components.
	
	Pythagoras' theorem can also be expressed in terms of vector energy. It can be said that the energy of the sum of orthogonal vectors is equal to the sum of their energies. With respect to the components of a vector, it can be said that the energy of the vector is equal to the sum of the energies of its components.
	
	\subsection{Basic data transformation}
	In the remainder of this article, when necessary, the data will undergo certain basic transformations, which will be defined here. For consistency, we assume that the data before transformation will be described as the vector $X={\left[X_{1},X_{2},\ … ,X_{m}\right]}^{T}$, and after transformation, it will become the vector $x={\left[x_{1},x_{2},\ldots ,x_{m}\right]}^{T}$:
	\begin{itemize}
		\item Random component extraction involves replacing the original random vector (attribute) with its random component:
		\begin{equation}
			{\forall }_{i}x_{i}=X_{i}-m,
		\end{equation}		
		where  is the mean of the vector’s elements.
		\item Data standardization involves replacing the original random vector (attribute) with its standardized random component:
		\begin{equation}
			{\forall }_{i}x_{i}=\frac{X_{i}-m}{s},
		\end{equation}
		where  is the mean of the vector’s elements, and  is its standard deviation. Standardization results in a random vector with a mean of zero and a standard deviation of one (and thus a variance of one). Formally speaking, standardization should be applied only to normally distributed random variables. Since this condition is not always met, standardization should be treated in this article merely as a formal procedure.
		\item Normalization to unit length is a transformation that involves replacing a random vector  with a random vector  of unit length. This transformation involves rescaling all components of the random vector relative to its length:
		\begin{equation}
			{\forall }_{i}x_{i}=\frac{X_{i}}{\left\lVert X\right\lVert }.
		\end{equation}
	\end{itemize}
	
	\section{Dimensionality reduction}
	Two methods of dimensionality reduction will be discussed. The first method applies to random component spaces and is performed using Principal Component Analysis (PCA). This method involves finding the principal components and discarding those components that carry the least statistical information about the analyzed data--that is, those with the smallest variance. The second method of dimensionality reduction applies to the space of the original attributes and is performed using Singular Value Decomposition (SVD). This method involves discarding those columns of the transformed data that carry the least information about the analyzed data.
	
	From a technical standpoint, both methods share certain characteristics. The key difference between them is that each operates in a different domain. The SVD method operates in the domain of attributes, while the PCA method operates in the domain of random components of attributes. The rest of this article will discuss both methods, first the PCA method and then the SVD method.
	
	\subsection{Dimensionality reduction in Principal Component Analysis (PCA)}
	Let $X_{m\times n}$ be a matrix containing $m$ rows with data stored in columns. Each column of the matrix $X$ is a standardized random variable. Each row in the matrix $X$ is a point in an $n$-dimensional data space. In the following discussion, a single data point will be denoted by the vector $x$.
	
	The fact that the random variables in the matrix $X$ are standardized random variables has two consequences:
	\begin{itemize}
		\item The random variables in the columns of the matrix $X$ are pure random components with zero means, that is, with reduced constant components.
		\item The unit variance of these variables prevents problems arising from their different (sometimes significantly different) ranges of values.
	\end{itemize}
	The covariance matrix for standardized random variables is identical to their correlation matrix. This matrix can be expressed as the product\footnote{In formula (\ref{eqCorel}) for a population or a large sample, $\frac{1}{n}$ may be used instead of $\frac{1}{n-1}$ \cite{Gniazdowski2023}.}:
	\begin{equation}\label{eqCorel}
		R=\frac{1}{n-1}X^{T}X.
	\end{equation}
	In principal component analysis for the matrix $R$, an eigenvalue problem is solved. Orthogonal eigenvectors form a new coordinate system in which all points from the input data space are reinterpreted. Finding successive principal components is equivalent to projecting all points from the input data space $X$ onto successive eigenvectors. This leads to the discovery of successive dimensions in the principal component space. First, a projection is performed onto the eigenvector corresponding to the largest eigenvalue. Next, projections are performed onto subsequent eigenvectors associated with the next decreasing eigenvalues. As a result of these projections, successive random vectors containing successive independent principal components are obtained.
	
	The first principal component explains the largest portion of the variance in the original variables; the second principal component explains slightly less of the variance in those variables. Similarly, subsequent principal components explain progressively less of the variance in the original variables.
	
	\subsubsection{Constructing principal components}
	Let $x$ denote a single point in the space of standardized random variables, represented by a single row in the matrix $X$. Let $p$ denote a single point in the principal component space, represented as a single row in the matrix $P$, which contains the principal components. The point $p$ can be found by projecting the point $x$ onto the directions of the following eigenvectors:
	\begin{equation}
		p=xV.
	\end{equation}
	This operation can be generalized to the entire dataset. Instead of the row denoted by $x$, one can consider the entire matrix $X$ containing the standardized random variables. Similarly, instead of the row denoted by $p$, one can consider the entire principal component matrix $P$. Then the transformation will take the form:
	\begin{equation}
		P=XV.
	\end{equation}
	
	\subsubsection{Methods for selecting a subset of principal components}
	The number of principal components should be chosen so that they represent the random variables at least to a satisfactory degree. There should be enough of them to account for an appropriate level of variance in the random variables. Several criteria for selecting the number of principal components have been described in the literature:
	\begin{itemize}
		\item Percentage criterion for the proportion of variance explained by principal components: the number of principal components is chosen such that the sum of the eigenvalues of the correlation matrices associated with the selected principal components exceeds a specified threshold relative to the trace of the correlation matrix.
		\item The scree plot criterion: The number of variables selected is equal to the number of eigenvalues located on the slope of the scree plot, above the so-called ''elbow.''
		\item Eigenvalue criterion: The number of principal components is equal to the number of eigenvalues that are greater than or equal to 1.
		\item Half-variable criterion: The number of principal components should be less than half the number of original random variables.
	\end{itemize}
	None of these criteria is strictly mandatory. Apart from the first criterion, the other three are practically useless. Only the first criterion is objective, as it refers to the average level of variance of the original variables reconstructed by the selected principal components. This means that the level of variance of some variables reconstructed based on this criterion will be higher than the average, but it also means that the reconstructed level of variance of other variables may be insufficient. Therefore, instead of the mean variance criterion, another criterion should be used that would allow for the selection of a sufficient number of principal components to represent the majority--that is, more than half--of the variance of each variable \cite{Gniazdowski2021}.
	
	It can be shown that the correlation coefficient matrix (denoted by $R\left(X,P\right) $) between the original random variables and the principal components representing these variables is identical to the product of the column matrix of eigenvectors $V$ and a diagonal matrix whose diagonal elements are the square roots of the successive, non-increasingly sorted eigenvalues \cite{Gniazdowski2023}:
	\begin{equation}\label{eqRXP}
		R\left(X,P\right)=\begin{pmatrix}v_{11} & \cdots  & v_{n1} \\ \vdots  & \ddots  & \vdots  \\ v_{1n} & \cdots  & v_{nn}\end{pmatrix}\cdot \begin{pmatrix}\sqrt{{\mathrm\lambda}_{1}} & \cdots  & 0 \\ \vdots  & \ddots  & \vdots  \\ 0 & \cdots  & \sqrt{{\mathrm\lambda}_{n}}\end{pmatrix}.
	\end{equation}
	In the calculated $R$ matrix, the rows correspond to the individual random variables, and the columns correspond to the principal components. Using the above equation, one can calculate the correlation coefficients between the original variables and the independent principal components. Based on these, one can also calculate the coefficients of determination, which measure the shared variance between a standardized original variable and a principal component.
	
	Since the principal components are independent, the variance of their sum is equal to the sum of their variances. This also applies to their subsequent components derived from the individual original variables. Therefore, if we calculate the cumulative coefficients of determination in successive rows, the successive elements in a given row will indicate what percentage of the variance of a given original variable is explained by the successive principal components. Thus, in the i-th row, the first element indicates what proportion of the variance of the i-th variable is represented by the first principal component. In the same row, the second element indicates what proportion of the variance of the i-th variable is represented by the first two principal components, the third element indicates what proportion is represented by the first three principal components, and so on...
	
	By specifying the desired level of explained variance for each of the original variables, one can determine the number of principal components that are  necessary to achieve that desired level.
	
	\subsubsection{Algorithm for reducing the number of principal components}
	In principal component analysis, dimensionality reduction takes place in the space of random components--more specifically, in the space of their representation as principal components. It involves discarding those principal components that carry too little information. The algorithm for selecting principal components consists of the following steps:
	\begin{enumerate}
		\item Standardize the random variables.
		\item Compute the covariance matrix. For standardized variables, the covariance matrix is identical to the correlation matrix.
		\item Solve the eigenvalue problem for the correlation matrix by computing the eigenvalues and their corresponding eigenvectors. The eigenvectors should be normalized to unit length.
		\item Sort the eigenvalues in non-ascending order. Sorting the eigenvalues also involves changing the order of the eigenvectors. The successive eigenvectors will become the successive columns of the matrix describing the directions of the axes of the new coordinate system.
		\item Select the number of eigenvectors such that the principal components account for the majority (more than 50\%) of the variance of each random variable.
		\item Project the random variables onto the reduced space of the new coordinate system to obtain the principal components.
	\end{enumerate}
	
	\subsection{Dimensionality reduction in SVD}
	Consider a data matrix $A_{m\times n}$, where $m$ is the number of rows in matrix $A$ and $n$ is the number of its columns. For the purposes of this article, we assume that $m > n$. Each individual row of matrix $A$ will represent one of $n$ row vectors. Each column of $A$ represents one of $m$ attributes. The rows and columns of matrix $A$ can also be viewed as vectors in $n$-dimensional and $m$-dimensional spaces, respectively. Matrix $A$ can be uniquely expressed as the following product \cite{Strang2006} \cite{Leskovec2020}:
	\begin{equation}\label{eqSVD}
		A=U\Sigma V^{T}.
	\end{equation}
	In the above expression, the matrices $U$ and $V$ are orthogonal matrices, and the matrix $\Sigma$ is a diagonal matrix. The columns of the matrix $U_{m\times{m}}$ are eigenvectors of the matrix $AA^{T}$, and the columns of the matrix $V_{n\times{n}}$ are eigenvectors of the matrix $A^{T}A$. The singular values on the diagonal of the matrix $\Sigma_{n\times n}$ are the square roots of the nonzero eigenvalues of both the matrix $AA^{T}$ and the matrix $A^{T}A$. SVD involves finding the matrices $V$, $\Sigma$, and $U$. The algorithm for finding these matrices is as follows:
	\begin{enumerate}
		\item Solve the eigenvalue problem for the matrix $A^{T}A$. The results will be:
		\begin{enumerate}
			\item The eigenvalues $\Lambda = \left\{ \lambda_{1}, \lambda_{2}, \ldots, \lambda_{n} \right\}$ sorted in non-ascending order.
			\item A $V_{n\times n}$ matrix whose columns are the successive eigenvectors corresponding to the successive eigenvalues sorted in non-ascending order.
		\end{enumerate}
		\item Given the eigenvector $\Lambda$, construct a diagonal matrix $\Sigma$ whose diagonal elements are the successive singular values, which are the square roots of the successive eigenvalues.
		\item Compute the matrix $A^{\prime}=AV$.
		\item Find the matrix $U$ as the product $U=A^{\prime}{\Sigma}^{-1}$.
	\end{enumerate}
	
	\begin{table}[tbh]
		\centering
		\caption{Matrix $A$ containing a set of points in 2-D space}\label{tab01:A}
		\fontsize{9}{12}\selectfont{
			\begin{tabular}{|c|c|}
				\hline
				A1&A2\\ \hline
				3&1.8\\
				3.1&2.4\\
				2.7&1.9\\
				3.2&2.3\\
				3.3&2.5\\ \hline
			\end{tabular}
		}
	\end{table}	
	
	\begin{figure}[tbh]
		\centering
		\includegraphics[width=0.75\linewidth]{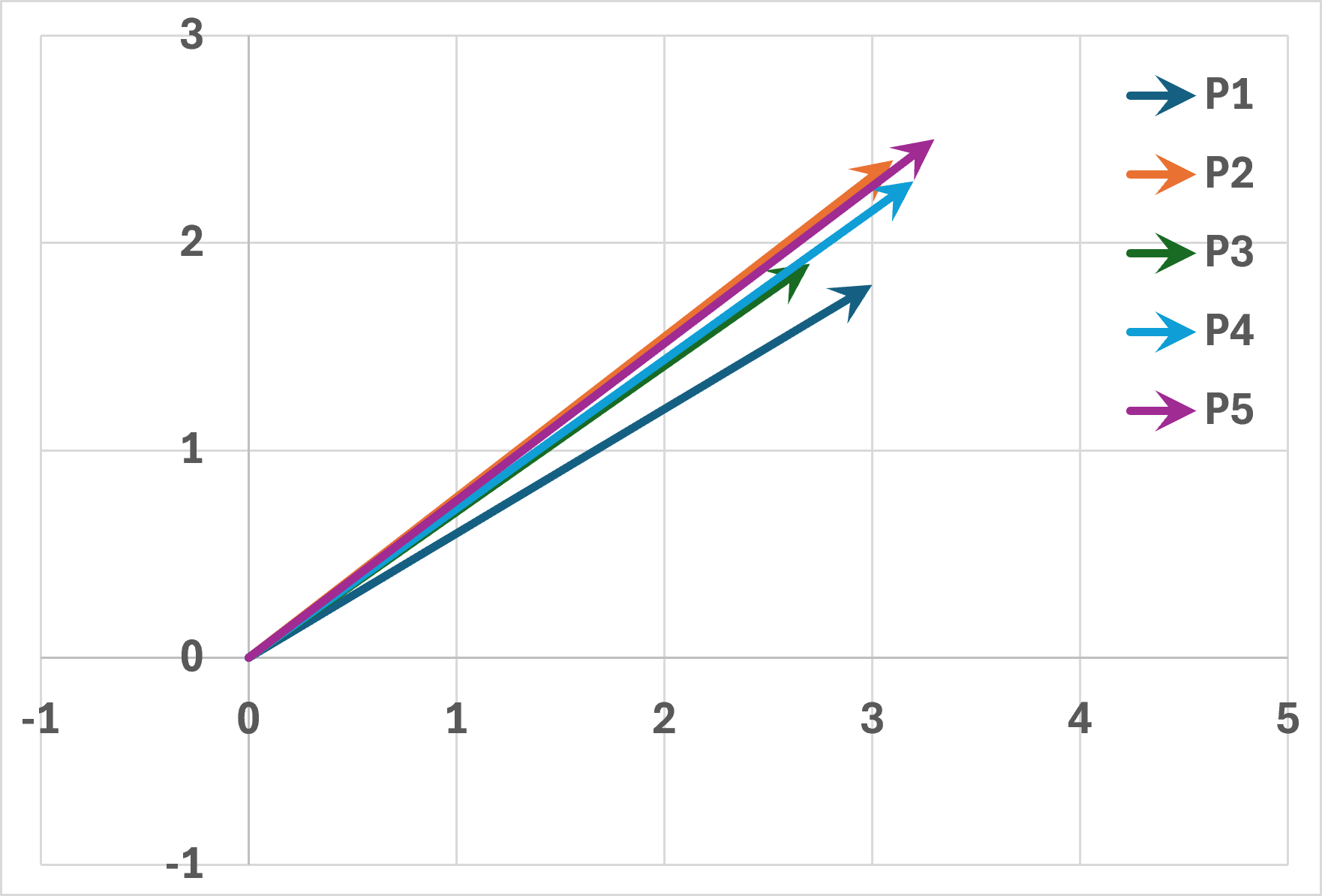}
		\caption{The set of points from Table \ref{tab01:A} in 2-D space}
		\label{fig01:matA}
	\end{figure}
	
	\subsubsection{Interpretation of the matrices in SVD}
	From the perspective of potential dimensionality reduction, the matrices or their products appearing in Equation (\ref{eqSVD}) are of significant importance. This subsection will discuss their algebraic interpretation. Since SVD analysis typically takes place in a multidimensional space, it is difficult to visualize graphically.  Here, an attempt will be made to illustrate the fundamental transformation of SVD analysis, along with an attempt at its geometric interpretation in 2-D space:
	\begin{itemize}
		\item \textbf{Matrix A:}\\
		Matrix $A$ is a matrix containing the input data. Table \ref{tab01:A} shows an example of the contents of matrix $A$. This matrix has two columns and five rows. Its successive columns represent two attributes. Each attribute corresponds to one dimension of the space. The rows of matrix $A$ represent points (row vectors) in a two-dimensional attribute space. In Figure \ref{fig01:matA}, these points are depicted as vectors on a plane.
		\item \textbf{Matrix $V$:}\\
		Matrix $V$ is an orthogonal matrix obtained by solving the eigenvalue problem for the matrix $A^{T}A$. Its columns are the eigenvectors corresponding to the eigenvalues of the matrix $A^{T}A$, sorted in non-ascending order:
		\begin{equation}
			V=\begin{pmatrix}0.813 & -0.582 \\ 0.582 & 0.813\end{pmatrix}.
		\end{equation}
		\item \textbf{Matrix $\Sigma$:}\\
		Matrix $\Sigma$ is a diagonal matrix whose diagonal elements are the singular values equal to the square roots of the eigenvalues of the matrix $A^{T}A$, sorted in non-ascending order:
		\begin{equation}
			\Sigma =\begin{pmatrix}8.430 & 0 \\ 0 & 0.339\end{pmatrix}.
		\end{equation}
		
		\begin{table}[tbh]
			\centering
			\caption{Matrix $A^{\prime}=AV$}\label{tab02:AV}
			\fontsize{9}{12}\selectfont{
				\begin{tabular}{|c|c|}
					\hline
					AV1&AV2\\ \hline
					3.487&-0.282\\
					3.918&0.147\\
					3.301&-0.026\\
					3.941&0.008\\
					4.139&0.112\\ \hline
				\end{tabular}
			}
		\end{table}	
		
		\begin{figure}[tbh]
			\centering
			\includegraphics[width=0.75\linewidth]{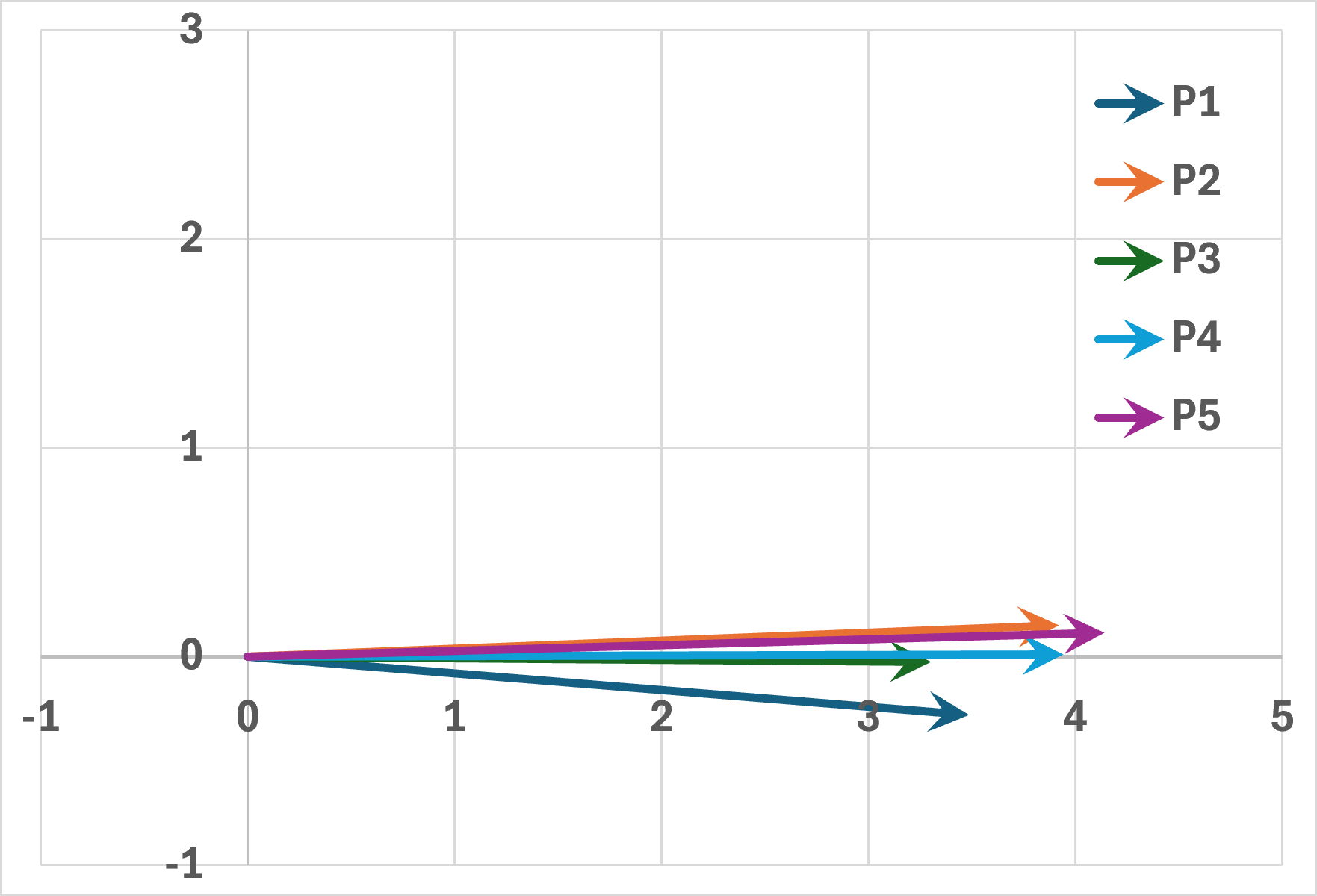}
			\caption{The set of points from Table \ref{tab02:AV} in 2-D space}
			\label{fig02:matAV}
		\end{figure}
		
		\begin{figure}[tbh]
			\centering
			\includegraphics[width=0.75\linewidth]{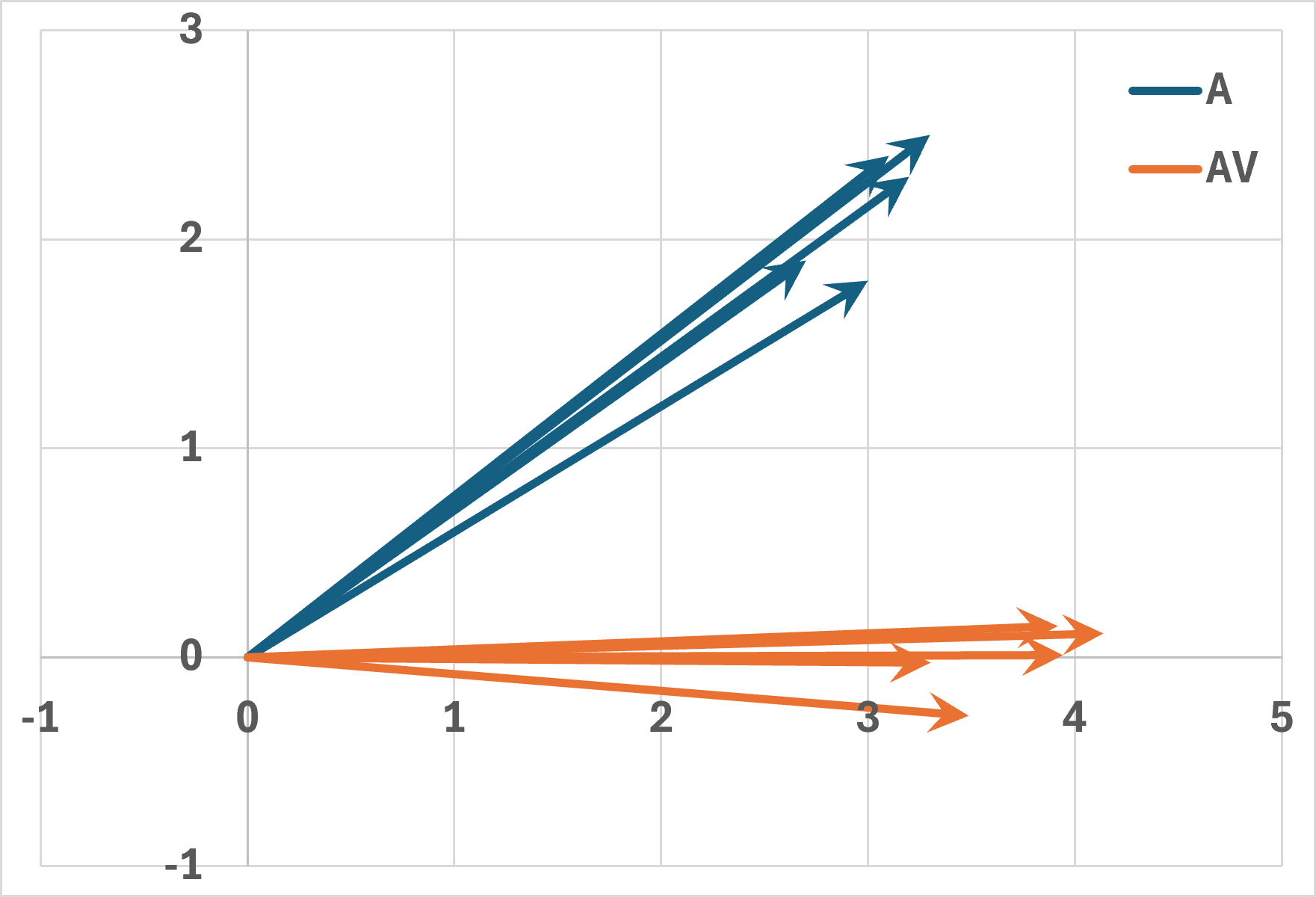}
			\caption{Row vectors from Table \ref{tab01:A} in the old (blue) coordinate system and from Table \ref{tab02:AV} in the new (orange) coordinate system}
			\label{fig03:matAiAV}
		\end{figure}
		
		\item \textbf{Matrix $A^{\prime} = AV$:}\\
		If both sides of equation (\ref{eqSVD}) are multiplied on the right-hand side by matrix $V$, the result is the product:
		\begin{equation}\label{eqAVeqUSigma}
			AV=U\Sigma V^{T}V=U\Sigma.
		\end{equation}
		The product $AV$ projects points (vectors) from the standard (original) coordinate system onto the coordinate system defined by the eigenvectors $V$. One can say that this is a new representation of the matrix $A$, which we will denote by $A^{\prime }$:
		\begin{equation}
			A^{\prime} = AV.
		\end{equation}
		Table \ref{tab02:AV} shows an example of the elements of matrix $A^{\prime}$, while Figure \ref{fig02:matAV} shows the vector representation of all its rows. It can be seen that matrix $A^{\prime}$ has the same size as matrix $A$, and also:
		\begin{itemize}
			\item The columns of the matrix $A^{\prime}$ are mutually orthogonal. The energy of each column vector in the matrix $A^{\prime}$ is equal to the corresponding eigenvalue of the matrix $A^{T}A$.
			\item As a result of the transformation $AV$, the standard coordinate system has been replaced by a coordinate system represented by the eigenvectors $V$. Consequently, the coordinates of the row vectors in matrix $A$ (Figure \ref{fig01:matA}) have changed to the form described as the row vectors of matrix $A^{\prime}$ (Figure \ref{fig02:matAV}). The transformation $AV$ did not change either the energy (and thus also the length) of the row vectors or their relative positions; it only changed their components\footnote{In the context described above, a single row of matrix $A$ and its corresponding row in matrix $A^{\prime}$ can be viewed as a first-order tensor. In matrix $A$, this is a tensor viewed in an unrotated coordinate system. In the matrix $A^{\prime}$, it is the same tensor, but viewed in a rotated coordinate system.}. In Figure \ref{fig03:matAiAV}, one can compare how the positions of the points changed when the coordinate system was changed.
		\end{itemize}
		\item\textbf{ Matrix $U$:}\\
		On the right-hand side of expression (\ref{eqAVeqUSigma}) is the product $U\Sigma$, whose first $n$ columns are identical to the matrix $A^{\prime}$. Therefore, the information content of the matrix $U\Sigma$ is identical to that of the matrix $A^{\prime}$. Due to the specific nature of the matrix $\Sigma$, the content of the first column of the matrix $U\Sigma$ is the product of the first column of the matrix $U$ and the square root of the first (largest) eigenvalue of the matrix $A^ {T}A$, the content of the second column is the product of the second column of the matrix $U$ and the square root of the second-largest eigenvalue of the matrix $A^{T}A$, and so on. Therefore, the matrix $U$ can be calculated as the product of the matrix $A^{\prime}$ and the inverse of the matrix $\Sigma$:
		\begin{equation}
			U=A^{\prime}\Sigma^{-1}.
		\end{equation}
		Since, in general, the matrix $U_{m\times{n}}$ is orthogonal, every vector of this matrix is a unit vector. Therefore, the first $n$ columns of the matrix $U_{m\times{n}}$ contain the unit-normalized vectors of the matrix $A^{\prime}$.
	\end{itemize}
	
	\subsubsection{An intuition about dimensionality reduction in SVD}
	Matrix $A^{\prime}$ requires further interpretation. Table \ref{tab02:AV} presents a simple example of a set of points whose coordinates were read in a rotated coordinate system. It can be seen that in Table \ref{tab02:AV}, the first component of each row vector dominates, while the second component is significantly smaller. In Figure \ref{fig02:matAV}, these same points are represented graphically as vectors in a plane. It can be seen that all vectors are close to the X-axis of the coordinate system.
	
	Intuition suggests that omitting the second component of the row vectors in Table \ref{tab02:AV} could be a way to reduce the dimensionality of the space in which the data are analyzed. If the second component of the row vectors were omitted, the dimensionality of the data space would be reduced to one dimension. However, this would not come without losses. Such a procedure would result in the loss of the energy contained in the row vectors (and thus also their lengths). There is hope that the anticipated loss would be small enough to be acceptable.
	
	Looking at Figure \ref{fig02:matAV}, dimensionality reduction can also be viewed as a geometric problem. Omitting the second component of the vectors representing points in space is equivalent to an orthogonal projection of each point onto the X-axis. It can be said that in multidimensional spaces, dimensionality reduction consists of an orthogonal projection of points from the original data space onto a certain subspace of that space.
	
	Since simplifying the description of data involves a loss of information, dimensionality reduction can be viewed as a trade-off between the desired simplification and the inevitable loss of information. This trade-off can be accepted or rejected. In the example shown in Table 2 and Figure 2, the error in representing the vectors in one-dimensional space is negligible. Therefore, in this case, the trade-off would be acceptable. In a multidimensional context, the decision to accept or reject the trade-off between the degree of dimensionality reduction and the associated loss of information is neither as intuitive nor as obvious. Therefore, the possible criteria for dimensionality reduction must be carefully analyzed.
	
	\subsubsection{Dimensionality reduction criteria in SVD}
	Dimensionality reduction in SVD is equivalent to the proper choice of the number of columns in the matrix $A^{\prime}=AV$. Two criteria for dimensionality reduction in SVD can be proposed. The first is global, relating to the columns of the matrix $A^{\prime}$, and the second is local, relating to its rows:
	\begin{itemize}
		\item A useful practical rule is to ensure that the number of columns in the matrix $AV$ is such that the sum of the squares of the singular values associated with those columns is at least 90\% of the sum of the squares of all singular values \cite{Leskovec2020}. Since the singular values are the square roots of the eigenvalues of the matrix $X^{T}X$, it can also be said that the matrix $AV$ should have enough columns so that the sum of the eigenvalues associated with these columns is at least 90\% of the sum of all eigenvalues. Since all column vectors in matrix $A^{\prime}$ are mutually orthogonal, by the Pythagorean theorem, the energy of their sum is equal to the sum of their individual energies. Using the concept of energy, we can say that in matrix $A^{\prime}$, enough columns should be retained so that the sum of the energies of the retained columns is at least 90\% of the energy of all columns. Since this criterion applies to the total information contained in the successive column vectors, it will be called the global energy criterion.
		\item Using the concept of row vector energy, we can propose a dimension-reduction criterion based on the row vector energy in the matrix $A^{\prime }=AV$. According to this criterion, it is proposed to retain as many columns of the matrix $A^{\prime }=AV$ as necessary so that none of the row vectors in the reduced space reproduces less than half of its original energy. Adopting this criterion guarantees that dimensionality reduction will allow for the reconstruction of most of the energy of each row vector. Its adoption means that, after dimensionality reduction, the lengths of all row vectors will be preserved by at least 70.71\%. Since this criterion refers to the representation of individual points in the data space, it will be called the local energy criterion. The adopted value of 50\% is arbitrary. Therefore, other arbitrary energy values can also be considered, such as 64\% or 81\%. Adopting 64\% retained energy will ensure that more than 80\% of the length of each reduced vector is preserved. If 81\% of the energy is retained, the length of each vector will be no less than 90\% of its original length.
	\end{itemize}
	
	\subsubsection{An alternative interpretation of the global dimensionality reduction criterion}
	By the Pythagorean theorem, the energy of a vector is equal to the sum of the energies of its components. In the case of the matrix $A^{\prime}$ under consideration, this applies to both row vectors and column vectors. The global energy criterion refers to the cumulative energy of successive columns, measured by successive eigenvalues. After dimensionality reduction, when the number of columns is $k$, this criterion indicates the total energy carried by all row vectors consisting of $k$ components. This energy is equal to the sum of the energies of $m$ row vectors containing $k$ components. By relating this value to the total energy of all row vectors before dimensionality reduction, a percentage value is obtained.
	
	The same result is obtained if, instead of the sum of the energies of all row vectors, one considers the average value of that energy. This means that the global dimensionality reduction criterion can be interpreted differently. Instead of dimensionality reduction that preserves an appropriate level of the global energy of the vectors--measured using the corresponding eigenvalues--we can speak of dimensionality reduction that preserves an appropriate level of the average energy of the row vectors. We can now require that, after dimensionality reduction, the average energy level of the k-element row vectors be no less than 90\%.
	
	By the very nature of the average value, the average energy value of 90\% obtained using the global criterion consists of those row vectors that retain more than 90\% of their original energy after reduction, but also those that retain energy at a level lower than 90\%. In this context, the local criterion is complementary to the global criterion. Just as the global criterion ensures that dimensionality reduction preserves the average energy level of all row vectors, the local criterion ensures that dimensionality reduction preserves most of the energy of each individual row vector.
	
	\subsection{PCA as a special case of SVD}
	To explain the relationship between PCA and SVD, the matrix X will be considered, whose attributes (columns) are standardized random variables. This matrix will be used first for SVD and then for PCA.
	
	In the case of SVD, the eigenvalue problem is solved for the matrix $X^{T}X$. As a result, the eigenvalues $\Lambda=\{\lambda_1>\lambda_2>\ldots>\lambda_n\}$  and the matrix $V$ of corresponding eigenvectors. This allows us to project the standardized random variables contained in the matrix $X$ onto the space of orthogonal eigenvectors $V$, thereby obtaining the matrix $X^{\prime}$:
	\begin{equation}\label{eqXprime}
		X^{\prime }=XV.
	\end{equation}
	On the other hand, in PCA, one must first find the correlation matrix $R$. For a matrix $X$ containing standardized variables, the correlation matrix $R$ is found using formula (\ref{eqRXP}). Solving the eigenvalue problem for the matrix $R$ leads to finding a set $V$ of eigenvectors with directions identical to those in SVD analysis, as well as to finding eigenvalues that are $(n-1)$ times smaller than in SVD analysis. And since the principal components $P$ are obtained by projecting the standardized random variables $X$ onto the space of eigenvectors, then:
	\begin{equation}\label{eqPC}
		P=XV.
	\end{equation}
	Comparing expressions (\ref{eqXprime}) and (\ref{eqPC}), we see that:
	\begin{equation}
		X^{\prime}=P.
	\end{equation}
	The above identity means that, for a given matrix $X$ containing standardized random variables, the results of projecting these variables onto the coordinate system defined by the eigenvectors of the correlation matrix $R$--calculated for these variables--are identical to the results of projecting them onto the coordinate system defined by the eigenvectors of the matrix $X^TX$. In both cases, the result of such a projection is the principal components.
	This means that, for standardized random variables, SVD is identical to PCA\footnote{This is true regardless of differences in the eigenvalues..}.
	
	\section{Examples of dimensionality reduction}
	To illustrate certain technical aspects that arise in the context of dimensionality reduction, some examples will be presented. Four datasets will be considered: an artificial dataset, a dataset representing a real random sample, and two datasets that are so-called community benchmarks.
	
	\begin{table}[tbh]
		\centering
		\caption{The analyzed TFM Dataset}\label{tab03:TFM}
		\fontsize{9}{12}\selectfont{
			\begin{tabular}{|c|c|c|c|c|c|c|}
				\hline
				Row No.&$A_1$&$A_2$&$A_3$&$A_4$&$A_5$&$A_6$\\ \hline
				1&24&21&9&0&0&3\\
				2&32&10&5&0&3&0\\
				3&12&16&5&0&0&0\\
				4&6&7&2&0&0&0\\
				5&43&31&20&0&3&0\\
				6&2&0&0&18&7&16\\
				7&0&0&1&32&12&0\\
				8&3&0&0&22&4&2\\
				9&1&0&0&34&27&25\\
				10&6&0&0&17&4&23\\ \hline
			\end{tabular}
		}
	\end{table}	
	
	\begin{table}[tbh]
		\centering
		\caption{
			The average level of variance in the TFM dataset explained by principal components}\label{tab04:AverVarTFM}
		\fontsize{9}{12}\selectfont{
			\begin{tabular}{|c|c|c|c|c|}
				\hline
				Principal .&\multirow{2}{*}{Eigenvalue}&Cumulative &Percentage &Cumulative  \\ 
				Component No.&& Eigenvalue& of Variance&Percentage of Variance\\ \hline
				1&4.199&4.199&69.99\%&69.99\% \\
				2&1.052&5.251&17.53\%&87.51\% \\
				3&0.486&5.737&8.11\%&95.62\% \\
				4&0.137&5.874&2.29\%&97.90\% \\
				5&0.114&5.988&1.90\%&99.80\%\\
				6&0.012&6&0.20\%&100\% \\ \hline
			\end{tabular}
		}
	\end{table}	
	
	\begin{table}[tbh]
		\centering
		\caption{Correlations between the original variables and the principal components for the TFM dataset}\label{tab05:R(XvsPCA)}
		\fontsize{9}{12}\selectfont{
			\begin{tabular}{|c|c|c|c|c|c|c|}
				\hline
				&$PC_{1}$&$PC_{2}$&$PC_{3}$&$PC_{4}$&$PC_{5}$&$PC_{6}$ \\ \hline
				$X_{1}$&0.891&0.346&0.047&0.259&0.130&-0.026 \\
				$X_{2}$&0.932&0.295&-0.010&-0.164&-0.116&-0.069 \\
				$X_{3}$&0.873&0.446&-0.089&-0.140&0.080&0.071 \\
				$X_{4}$&-0.888&0.252&-0.309&-0.095&0.205&-0.038 \\
				$X_{5}$&-0.713&0.626&-0.232&0.109&-0.183&0.014 \\
				$X_{6}$&-0.692&0.437&0.571&-0.053&0.037&-0.003 \\ \hline
			\end{tabular}
		}
	\end{table}	
	
	\begin{table}[tbh]
		\centering
		\caption{Coefficients of determination measuring the level of common variance between the original variables and the principal components for the TFM dataset}\label{tab06:D(XvsPCA)}
		\fontsize{9}{12}\selectfont{
			\begin{tabular}{|c|c|c|c|c|c|c|}
				\hline
				&$PC_{1}$&$PC_{2}$&$PC_{3}$&$PC_{4}$&$PC_{5}$&$PC_{6}$ \\ \hline
				$X_{1}$&79.32\%&11.99\%&0.23\%&6.71\%&1.69\%&0.07\% \\
				$X_{2}$&86.80\%&8.69\%&0.01\%&2.68\%&1.35\%&0.48\% \\
				$X_{3}$&76.25\%&19.85\%&0.80\%&1.96\%&0.65\%&0.50\% \\
				$X_{4}$&78.85\%&6.33\%&9.54\%&0.91\%&4.22\%&0.14\% \\
				$X_{5}$&50.84\%&39.22\%&5.40\%&1.18\%&3.33\%&0.02\% \\
				$X_{6}$&47.86\%&19.07\%&32.66\%&0.28\%&0.13\%&0.00\% \\ \hline				
			\end{tabular}
		}
	\end{table}	
	
	\begin{table}[tbh]
		\centering
		\caption{Cumulative variance of the original variables explained by successive principal components for the TFM dataset}\label{tab07:CumulD(XvsPCA)}
		\fontsize{9}{12}\selectfont{
			\begin{tabular}{|c|c|c|c|c|c|c|}
				\hline
				&$PC_{1}$&$PC_{2}$&$PC_{3}$&$PC_{4}$&$PC_{5}$&$PC_{6}$ \\ \hline
				$X_{1}$&79.32\%&91.31\%&91.54\%&98.25\%&99.93\%&100\%\\
				$X_{2}$&86.80\%&95.49\%&95.50\%&98.17\%&99.52\%&100\%\\
				$X_{3}$&76.25\%&96.10\%&96.90\%&98.86\%&99.50\%&100\%\\
				$X_{4}$&78.85\%&85.19\%&94.73\%&95.64\%&99.86\%&100\%\\
				$X_{5}$&50.84\%&90.06\%&95.47\%&96.65\%&99.98\%&100\%\\
				$X_{6}$&47.86\%&66.92\%&99.58\%&99.86\%&100.00\%&100\%\\ \hline
				Min. in the column&47.86\%&66.92\%&91.54\%&95.64\%&99.50\%&100.00\%\\ \hline							
			\end{tabular}
		}
	\end{table}	
	
	\begin{table}[tbh]
		\centering
		\caption{Levels of variance explained by successive principal components according to various criteria for the TFM dataset}\label{tab08:MinVarTFM}
		\fontsize{9}{12}\selectfont{
			\begin{tabular}{|c|c|c|c|c|c|c|}
				\hline
				PC No.&1&2&3&4&5&6\\ \hline
				ScreePlt&69.99\%&17.53\%&8.11\%&2.29\%&1.90\%&0.20\%\\
				AverVar&69.99\%&87.51\%&95.62\%&97.90\%&99.80\%&100\%\\
				MinVar&47.86\%&66.92\%&91.54\%&95.64\%&99.50\%&100\%\\ \hline										
			\end{tabular}
		}
	\end{table}	
	
	\begin{figure}[tbh]
		\centering
		\includegraphics[width=0.75\linewidth]{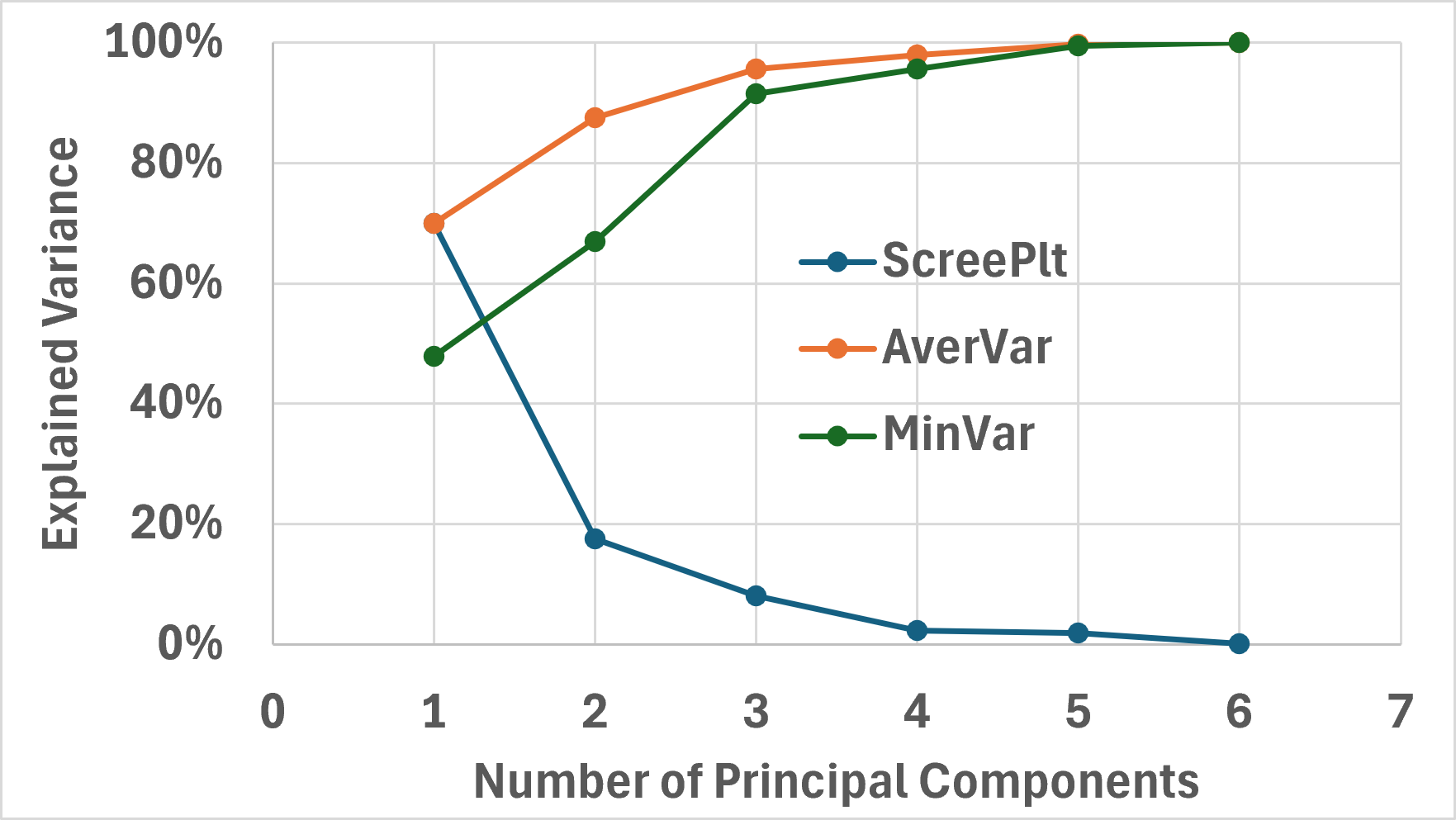}
		\caption{Levels of variance explained by successive principal components (Table \ref{tab08:MinVarTFM}) for the TFM dataset}\label{fig04:minVarTFM}
	\end{figure}	
	
	\subsection{Example 1: Toy Document -- Term Frequency Matrix}
	Table \ref{tab03:TFM} shows an example of artificial data \cite{Hand2001} that will demonstrate, step by step, how to reduce the dimensionality, first using PCA and then using SVD\footnote{This is data from the book \cite{Hand2001}, from subsection 14.3.1 titled “Representation of Text” (Table 14.2). The authors call this data ''A Toy Document-Term Matrix''.}. 	
	To simplify the terminology, in the remainder of this article, instead of “Term Frequency Matrix,” this set will be called the ''TFM dataset''.
	
	\subsubsection{An example of dimensionality reduction in PCA}
	To perform a principal component analysis, the dataset was standardized, and then a correlation matrix was determined, for which the eigenvalue problem was solved. As a result, a set of eigenvalues $\Lambda$ was obtained:
	\begin{equation}
		\Lambda =\left\{4.199,\,1.052,\,0.486,\,0.137,\,0.114,\,0.012\right\}.
	\end{equation}
	The matrix $V$ was also obtained, whose columns are the eigenvectors corresponding to the respective eigenvalues:
	\begin{equation}
		V=\begin{pmatrix}0.435 & 0.338 & 0.068 & 0.699 & 0.385 & -0.235 \\ 0.455 & 0.287 & -0.014 & -0.442 & -0.345 & -0.630 \\ 0.426 & 0.435 & -0.128 & -0.378 & 0.239 & 0.643 \\ -0.433 & 0.245 & -0.443 & -0.257 & 0.609 & -0.344 \\ -0.348 & 0.611 & -0.333 & 0.294 & -0.541 & 0.125 \\ -0.338 & 0.426 & 0.819 & -0.144 & 0.109 & -0.026\end{pmatrix}.
	\end{equation}
	Based on the percentage of variance explained by the principal components, the average level of variance explained for the variables in Table \ref{tab03:TFM} was calculated. The results are presented in Table \ref{tab04:AverVarTFM}. The last column of this table shows that, with two principal components, the average level of variance explained for the original variables is 87.51\%.
	
	The resulting average level of variance does not guarantee that the two principal components will explain most of the variation in each individual variable. To determine the number of principal components needed to explain most of the variance in each variable, formula (\ref{eqRXP}) was used to calculate the correlations between the original variables and the principal components (Table \ref{tab05:R(XvsPCA)}), as well as the corresponding coefficients of determination (Table \ref{tab06:D(XvsPCA)}). Cumulative values were calculated for the coefficients of determination, which indicate the level of variation in each original variable explained by successive principal components (Table \ref{tab07:CumulD(XvsPCA)}). The last row of Table \ref{tab07:CumulD(XvsPCA)} lists the minimum values in each column. These values indicate the level of variance explained by each principal component for the variable that is least well represented by those components.
	
	Table \ref{tab08:MinVarTFM} was created based on the last two columns of Table \ref{tab04:AverVarTFM} and the last row of Table \ref{tab07:CumulD(XvsPCA)}. This table compares the levels of variance explained obtained using various dimensionality reduction criteria in PCA:
	\begin{itemize}
		\item The row labeled ''ScreePlt'' is identical to the penultimate column of Table \ref{tab04:AverVarTFM}. This row shows the eigenvalues expressed as percentages of their sum. Its successive values, as shown in the graph, reflect the shape of a scree plot.
		\item The row labeled ''AverVar'' is identical to the last column of Table \ref{tab04:AverVarTFM}. This row reports the level of average variance of all original variables explained by successive principal components.
		\item The row labeled ''MinVar'' is identical to the last row of Table \ref{tab07:CumulD(XvsPCA)}. The contents of this row indicate the level of variance of the variable that is least well represented by the successive principal components.
	\end{itemize}
	Figure \ref{fig04:minVarTFM} graphically illustrates the data in Table \ref{tab08:MinVarTFM}. A detailed analysis of the data on which the graph is based revealed that two principal components ($N_{P}=2$) are sufficient to account for the majority (over 50\%) of the variance of all six random variables in the original dataset (MinVar = 66.92\%). With 2 principal components, the average representation of the variance of the original random variables was 87.51\% (AverVar).
	
	\begin{table}[tbh]
		\centering
		\caption{The energy of the cells in matrix $A$ for the TFM dataset}\label{tab09:EnergyTFM}
		\fontsize{9}{12}\selectfont{
			\begin{tabular}{|c|c|c|c|c|c|c|c|}\hline
				Row No.&$A_1$&$A_2$&$A_3$&$A_4$&$A_5$&$A_6$&Row Energy \\ \hline
				1&576&441&81&0&0&9&1107\\
				2&1024&100&25&0&9&0&1158\\
				3&144&256&25&0&0&0&425\\
				4&36&49&4&0&0&0&89\\
				5&1849&961&400&0&9&0&3219\\
				6&4&0&0&324&49&256&633\\
				7&0&0&1&1024&144&0&1169\\
				8&9&0&0&484&16&4&513\\
				9&1&0&0&1156&729&625&2511\\
				10&36&0&0&289&16&529&870 \\ \hline														
			\end{tabular}
		}
	\end{table}	
	
	\begin{table}[tbh]
		\centering
		\caption{The matrix $A^{\prime}=AV$, obtained by rotating the coordinate system for the TFM dataset}\label{tab10:A'TFM}
		\fontsize{9}{12}\selectfont{
			\begin{tabular}{|c|c|c|c|c|c|c|}\hline
				Row No.&$Col_1$&$Col_2$&$Col_3$&$Col_4$&$Col_5$&$Col_6$ \\ \hline
				1&30.90&-11.49&1.67&3.13&-2.26&-1.56   \\
				2&30.31&-10.78&0.21&-10.37&3.55&-1.68 \\
				3&18.00&-7.71&-0.84&5.54&-1.84&-2.58 \\
				4&8.38&-3.56&-0.32&1.92&-0.74&-1.35 \\
				5&52.71&-20.61&-1.72&2.12&0.68&2.94 \\
				6&10.81&21.91&5.17&-0.36&-3.01&0.26 \\
				7&11.51&28.01&-15.83&-0.19&-1.20&0.21 \\
				8&9.53&17.77&-8.76&-2.77&-4.70&-0.34 \\
				9&19.92&45.08&4.45&3.11&7.26&-0.38 \\
				10&14.21&21.83&12.07&-2.77&-6.17&0.51 \\ \hline
			\end{tabular}
		}
	\end{table}

	\begin{table}[tbh]
		\centering
		\caption{The energy of the cells, column vectors, and row vectors in the matrix $A^{\prime}$ calculated for the TFM dataset}\label{tab11:EnergyA'TFM}
		\fontsize{9}{12}\selectfont{
			\begin{tabular}{|c|c|c|c|c|c|c|c|}\hline
				Row No.&$Col_1$&$Col_2$&$Col_3$&$Col_4$&$Col_5$&$Col_6$ &Row Energy \\ \hline
				1&954.798&132.048&2.804&9.816&5.109&2.428&1107.003\\
				2&918.884&116.211&0.043&107.475&12.584&2.806&1158.003\\
				3&324.025&59.503&0.708&30.685&3.4&6.678&424.999\\
				4&70.166&12.681&0.104&3.672&0.552&1.824&88.999\\
				5&2777.891&424.57&2.956&4.477&0.465&8.641&3219\\
				6&116.752&480.223&26.775&0.13&9.054&0.066&633\\
				7&132.434&784.566&250.478&0.037&1.44&0.046&1169.001\\
				8&90.743&315.652&76.727&7.659&22.106&0.113&513\\
				9&396.882&2031.765&19.804&9.697&52.709&0.142&2510.999\\
				10&201.975&476.387&145.576&7.692&38.103&0.263&869.996\\ \hline
				Column Energy&5984.55&4833.606&525.975&181.339&145.521&23.005&$\Sigma=11694$ \\ \hline
			\end{tabular}
		}
	\end{table}	
	
	\begin{table}[tbh]
		\centering
		\caption{The cumulative energy of successive columns of the matrix $A^{\prime}$ for the TFM dataset}\label{tab12:CumulEnergyA'TFM}
		\fontsize{9}{12}\selectfont{
			\begin{tabular}{|c|c|c|c|c|c|c|}\hline
				Column No.&1&2&3&4&5&6\\ \hline
				Eigenvalues&5984.55&4833.61&525.98&181.34&145.52&23\\
				Energy of  columns&51.18\%&41.33\%&4.5\%&1.55\%&1.24\%&0.2\%\\
				Cumulative energy of  columns&51.18\%&92.51\%&97.01\%&98.56\%&99.8\%&100\%\\
				Average energy of row vectors&51.18\%&92.51\%&97.01\%&98.56\%&99.8\%&100\%\\ \hline
			\end{tabular}
		}
	\end{table}	
	
	\begin{table}[tbh]
		\centering
		\caption{Cumulative energy in the rows of matrix $A^{\prime}$ for the TFM dataset}\label{tab13:CumulRowTFM}
		\fontsize{9}{12}\selectfont{
			\begin{tabular}{|c|c|c|c|c|c|c|}\hline
				Row No.&$Col_1$&$Col_2$&$Col_3$&$Col_4$&$Col_5$&$Col_6$ \\ \hline
				1&954.798&1086.845&1089.650&1099.465&1104.575&1107\\
				2&918.884&1035.095&1035.137&1142.612&1155.196&1158\\
				3&324.025&383.528&384.236&414.921&418.321&425\\
				4&70.166&82.847&82.952&86.624&87.176&89\\
				5&2777.891&3202.461&3205.417&3209.894&3210.359&3219\\
				6&116.752&596.976&623.750&623.880&632.934&633\\
				7&132.434&917.000&1167.478&1167.515&1168.954&1169\\
				8&90.743&406.395&483.122&490.781&512.886&513\\
				9&396.882&2428.647&2448.450&2458.147&2510.857&2511\\
				10&201.975&678.363&823.939&831.631&869.734&870\\ \hline					
			\end{tabular}
		}
	\end{table}	
	
	\begin{table}[tbh]
		\centering
		\caption{The cumulative energy of the rows of matrix $A^{\prime}$, expressed as a percentage, for the TFM dataset }\label{tab14:CumulRowProcTFM}
		\fontsize{9}{12}\selectfont{
			\begin{tabular}{|c|c|c|c|c|c|c|}\hline
				Row No&$Col_1$&$Col_2$&$Col_3$&$Col_4$&$Col_5$&$Col_6$\\ \hline 
				1&86.25\%&98.18\%&98.43\%&99.32\%&99.78\%&100\%\\
				2&79.35\%&89.39\%&89.39\%&98.67\%&99.76\%&100\%\\
				3&76.24\%&90.24\%&90.41\%&97.63\%&98.43\%&100\%\\
				4&78.84\%&93.09\%&93.20\%&97.33\%&97.95\%&100\%\\
				5&86.30\%&99.49\%&99.58\%&99.72\%&99.73\%&100\%\\
				6&18.44\%&94.31\%&98.54\%&98.56\%&99.99\%&100\%\\
				7&11.33\%&78.44\%&99.87\%&99.87\%&100\%&100\%\\
				8&17.69\%&79.22\%&94.18\%&95.67\%&99.98\%&100\%\\
				9&15.81\%&96.72\%&97.51\%&97.90\%&99.99\%&100\%\\
				10&23.22\%&77.97\%&94.71\%&95.59\%&99.97\%&100\%\\ \hline
				Min. in the column&11.33\%&77.97\%&89.39\%&95.59\%&97.95\%&100\%\\ \hline													
			\end{tabular}
		}
	\end{table}	
	
	\begin{figure}[tbh]
		\centering
		\includegraphics[width=0.75\linewidth]{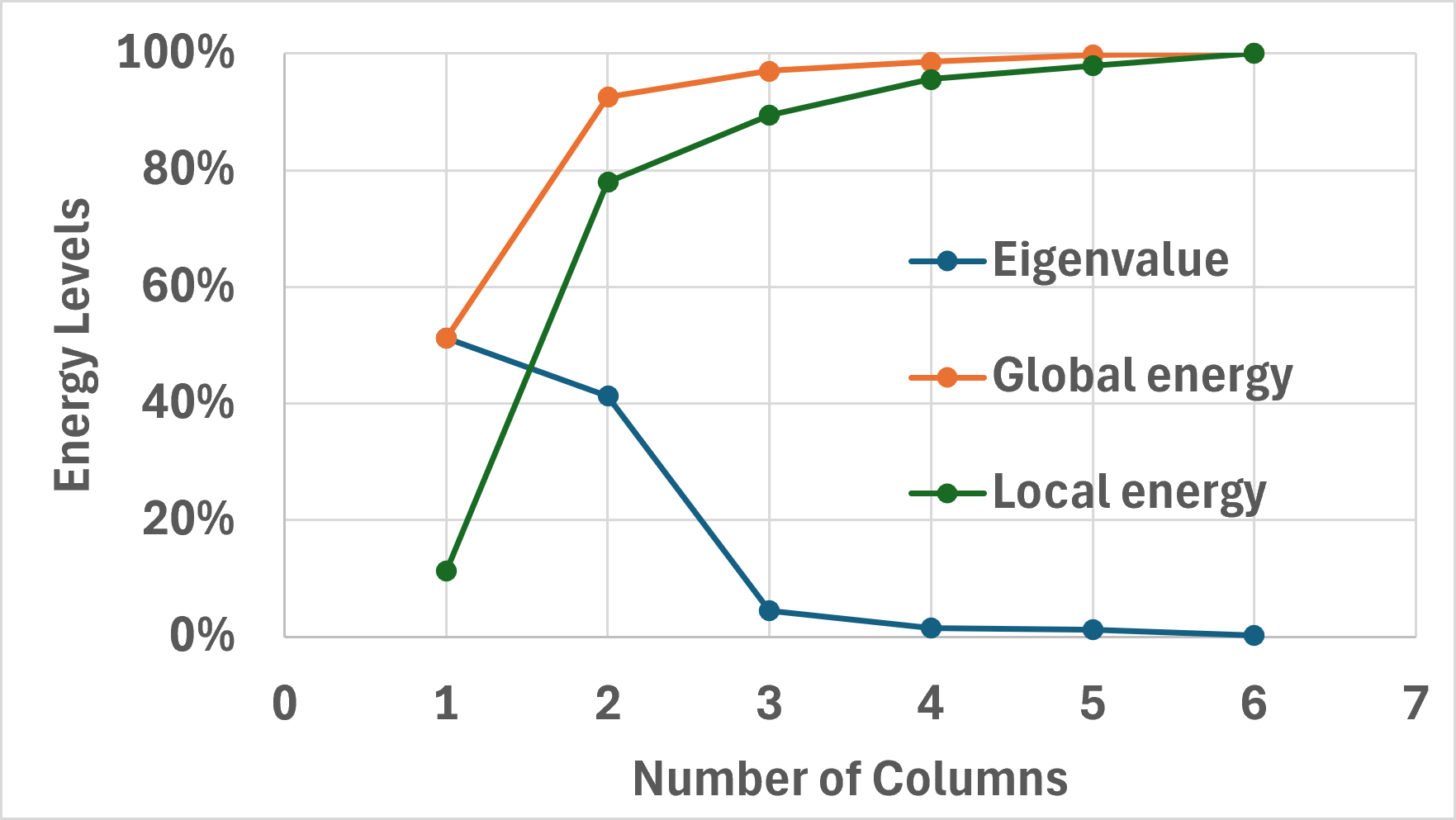}
		\caption{Comparison of energy for different dimensionality reduction criteria for the TFM dataset}
		\label{fig05:cmpEnTFM}
	\end{figure}
	
	\begin{table}[tbh]
		\centering
		\caption{Comparison of energy for different dimensionality reduction criteria for the TFM dataset}\label{tab15:ComparGlobLocTFM}
		\fontsize{9}{12}\selectfont{
			\begin{tabular}{|c|c|c|c|}\hline
				Column No.&Column Energy&Global criterion&Local criterion\\ \hline
				1&51.18\%&51.18\%&11.33\%\\
				2&41.33\%&92.51\%&77.97\%\\
				3&4.50\%&97.01\%&89.39\%\\
				4&1.55\%&98.56\%&95.59\%\\
				5&1.24\%&99.80\%&97.95\%\\
				6&0.20\%&100\%&100\%\\ \hline				
			\end{tabular}
		}
	\end{table}	
	
	\begin{table}[tbh]
		\centering
		\caption{Different levels of dimensionality reduction for the TFM dataset presented in Table \ref{tab03:TFM}}\label{tab16:ComparTFM}
		\fontsize{9}{12}\selectfont{
			\begin{tabular}{|c|c|c|}\hline
				Criteria&$N_{Glob}$, $N_{Loc50}$, $N_{Loc64}$, $ N_{P}$&$N_{Loc81}$ \\ \hline
				No. of Columns&2&3\\
				Eigenvalue&41.33\%&4.50\%\\
				Global energy&92.51\%&97.01\%\\
				Local energy&77.97\%&89.39\% \\ \hline							
			\end{tabular}
		}
	\end{table}	
	
	\subsubsection{An example of dimensionality reduction using SVD}
	The data set from Table \ref{tab03:TFM} was also subjected to SVD. Table \ref{tab09:EnergyTFM} shows the energy of individual cells, and the last column of the table shows the calculated energy values for each of the row vectors.
	To perform the SVD, the following product was calculated for the data in Table \ref{tab03:TFM}:
	\begin{equation}
		A^{T}A=\begin{pmatrix}3679 & 2391 & 1308 & 238 & 302 & 273 \\ 2391 & 1807 & 953 & 0 & 123 & 63 \\ 1308 & 953 & 536 & 32 & 87 & 27 \\ 238 & 0 & 32 & 3277 & 1584 & 1573 \\ 302 & 123 & 87 & 1584 & 972 & 887 \\ 273 & 63 & 27 & 1573 & 887 & 1423\end{pmatrix}.
	\end{equation}
	For the matrix $A^{T}A$, the eigenvalue problem was solved, yielding the set of eigenvalues $\Lambda$:
	\begin{equation}
		\Lambda =\left\{5984.55,\ 4833.61,\ 525.98,\ 181.34,\ 145.52,\ 23\right\}.
	\end{equation}
	Also, matrix $V$ was obtained, whose successive columns contain the successive eigenvectors corresponding to the successive eigenvalues:
	\begin{equation}
		V=\begin{pmatrix}0.735 & -0.279 & 0.041 & -0.607 & 0.083 & -0.065 \\ 0.490 & -0.235 & -0.060 & 0.716 & -0.176 & -0.398 \\ 0.268 & -0.121 & -0.074 & 0.276 & -0.006 & 0.912 \\ 0.283 & 0.742 & -0.475 & -0.081 & -0.372 & -0.001 \\ 0.183 & 0.366 & -0.047 & 0.178 & 0.892 & -0.057 \\ 0.185 & 0.410 & 0.873 & 0.067 & -0.170 & 0.050\end{pmatrix}.
	\end{equation}
	Table \ref{tab10:A'TFM} shows matrix $A^{\prime}$, obtained as the product $A^{\prime} = AV$. This product projects the row vectors of matrix $A$ onto the eigenvector space $V$. The projection does not change either the lengths of the row vectors or the angles between them. This projection only changes their coordinates.
	
	To reduce the dimensionality of matrix$A^{\prime}$, the cell energy, row energy, and column energy were calculated. The results are presented in Table \ref{tab11:EnergyA'TFM}. Using the above calculations, both the global energy criterion and the local energy criterion can be applied for dimensionality reduction.
	
	Using the global energy criterion, it can be observed that the energy of the successive columns of matrix $A^{\prime}$ is equal to the eigenvalues of matrix $A^{T}A$. The energy of individual columns is presented as a percentage. The cumulative energy as a percentage and the average energy of the row vectors as a percentage were also estimated for each column. The results are presented in Table \ref{tab12:CumulEnergyA'TFM}. The average energy of the first component of the row vectors is only 51.18\%. Only the energy of the two columns of matrix $A^{\prime}$ accounts for 92.5\% of the average energy of the row vectors. This means that when matrix $A^{\prime}$ is reduced to two columns, the conditions of the global energy criterion are satisfied.
	
	To apply the local energy criterion, a matrix of cumulative energies was calculated for each row based on the data in Table \ref{tab11:EnergyA'TFM} (Table \ref{tab13:CumulRowTFM}). The results were normalized relative to the total energy of each row vector and presented as percentages in Table \ref{tab14:CumulRowProcTFM}. The last row of this table lists the minimum values for each column. 
	When reducing the dimensionality to a single column of matrix $A^{\prime}$, the energy of the shortest row vector (here: row 7) is only 11.33\%. Reducing the dimension to two columns represents 77.97\% of the minimum local energy (here: for row 10).
	
	Table \ref{tab15:ComparGlobLocTFM} compares the energy for various dimensionality reduction criteria. The contents of Table \ref{tab15:ComparGlobLocTFM} are shown in Figure \ref{fig05:cmpEnTFM}. Both the global criterion and the local criterion of maximum energy for individual rows allow the data space to be reduced to two columns. It can be observed that reducing the dimension of matrix $A^{\prime}$ to two columns not only preserves most of the energy (over 50\%) of each row vector ($N_{Loc50}$), but is also sufficient to satisfy the local energy criterion, allowing for the reconstruction of at least 64\% of the energy (i.e., over 80\% of the length) of each row vector ($N_{Loc64}$). On the other hand, three columns are sufficient to recover at least 81\% of the energy (90\% of the length) of each row vector ($N_{Loc81}$). The summary results of the reduction are presented in Table \ref{tab16:ComparTFM}.
	
	\begin{figure}[tbh]
		\centering
		\includegraphics[width=0.75\linewidth]{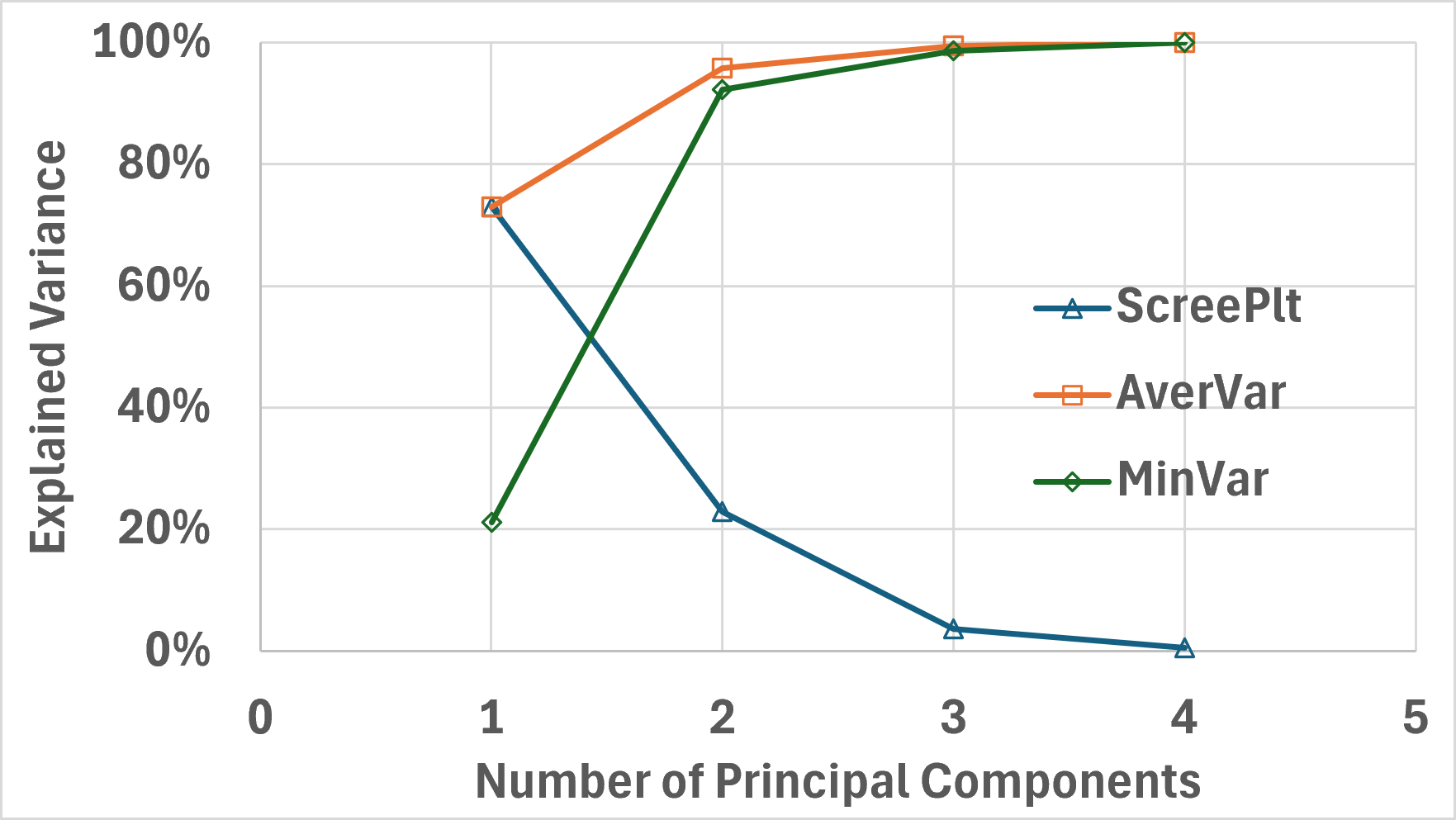}
		\caption{The levels of variance explained by successive principal components for the Iris dataset}
		\label{fig06:minVarIris}
	\end{figure}
	
	\begin{figure}[tbh]
		\centering
		\includegraphics[width=0.75\linewidth]{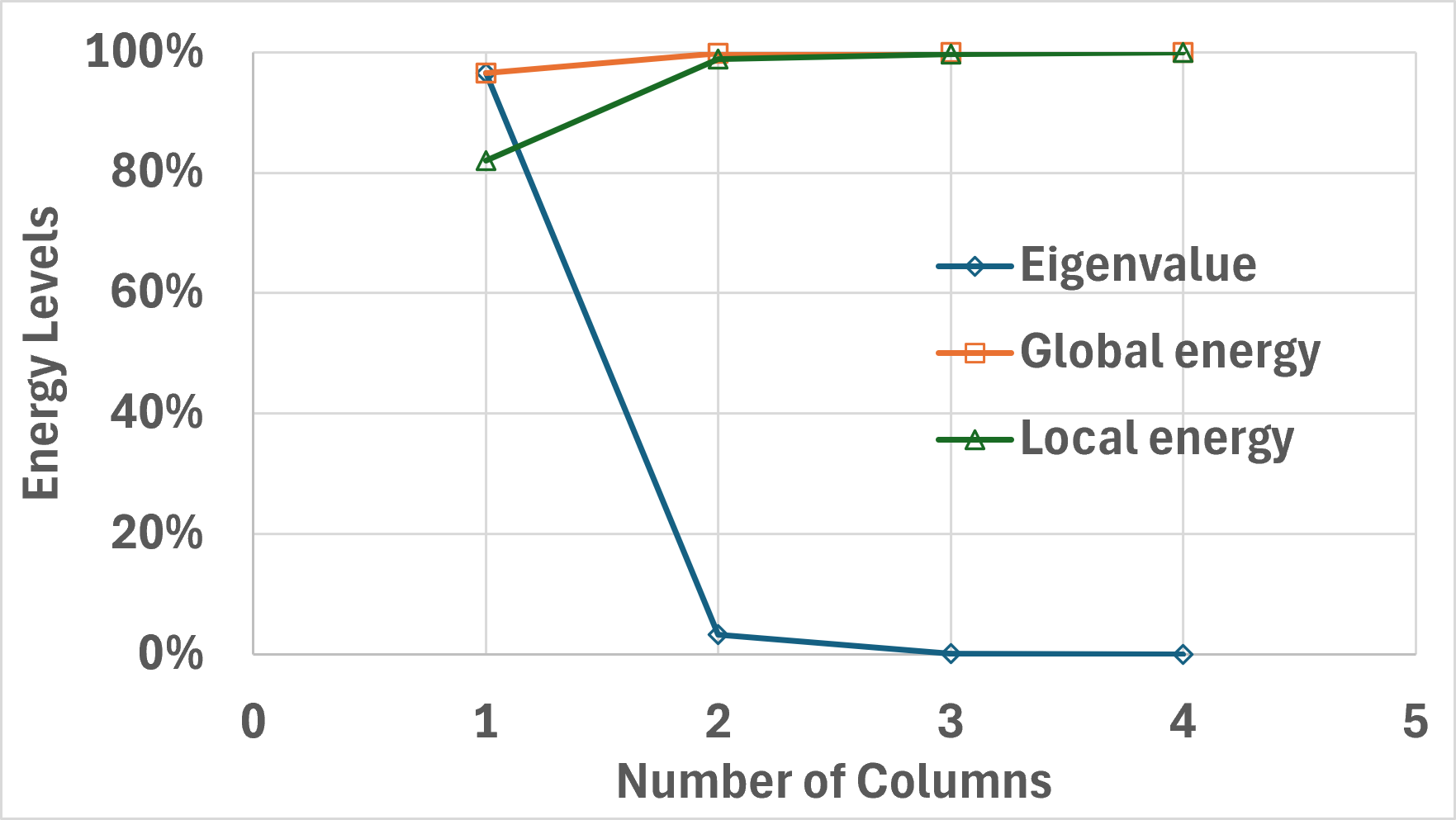}
		\caption{The energy levels represented by the successive columns of the matrix $A^{\prime}=AV$ for the Iris dataset}
		\label{fig07:energyIris}
	\end{figure}
	
	\begin{table}[tbh]
		\centering
		\caption{
			Different levels of dimensionality reduction for the Iris dataset}\label{tab17:criteriaIris}
		\fontsize{9}{12}\selectfont{
			\begin{tabular}{|c|c|c|c|c|c|c|}\hline
				Criteria&$N_{Glob}$, $N_{Loc50}, \ldots, N_{Loc81}$&$N_{P}$\\ \hline
				No. of Columns&1&2\\
				Eigenvalue&96.53\%&3.31\%\\
				Global energy&96.53\%&99.84\%\\
				Local energy&82.02\%&98.83\%\\ \hline						
			\end{tabular}
		}
	\end{table}	
	
	\subsection{Example 2: Iris Dataset}
	The data used for the analysis consisted of data describing iris flowers, as proposed by Sir Ronald Fisher in 1930 \cite{Fisher1936}. The data table contains four columns of numerical data and a fifth column of nominal data. Dimensionality reduction was performed in the space of the numerical columns.
	
	Figure \ref{fig06:minVarIris} shows the levels of variance explained by PCA as a function of the number of principal components. The line labeled ''ScreePlt'' represents a scree plot for the eigenvalues of the correlation matrix, expressed as percentages. The lines labeled ''AverVar'' and ''MinVar'' represent the average and minimum levels of variance recovery, respectively. Figure \ref{fig07:energyIris} shows a corresponding plot for SVD. The line labeled ''Eigenvalue'' represents the scree plot for the eigenvalues of the matrix $A^TA$, expressed as percentages. The lines labeled ''Global Energy'' and ''Local Energy'' show the levels of energy recovered after reducing the number of columns for global and local dimensionality reduction criteria, respectively. Table \ref{tab17:criteriaIris} summarizes the results obtained after dimensionality reduction based on various criteria.
	
	\begin{figure}[tbh]
		\centering
		\includegraphics[width=0.75\linewidth]{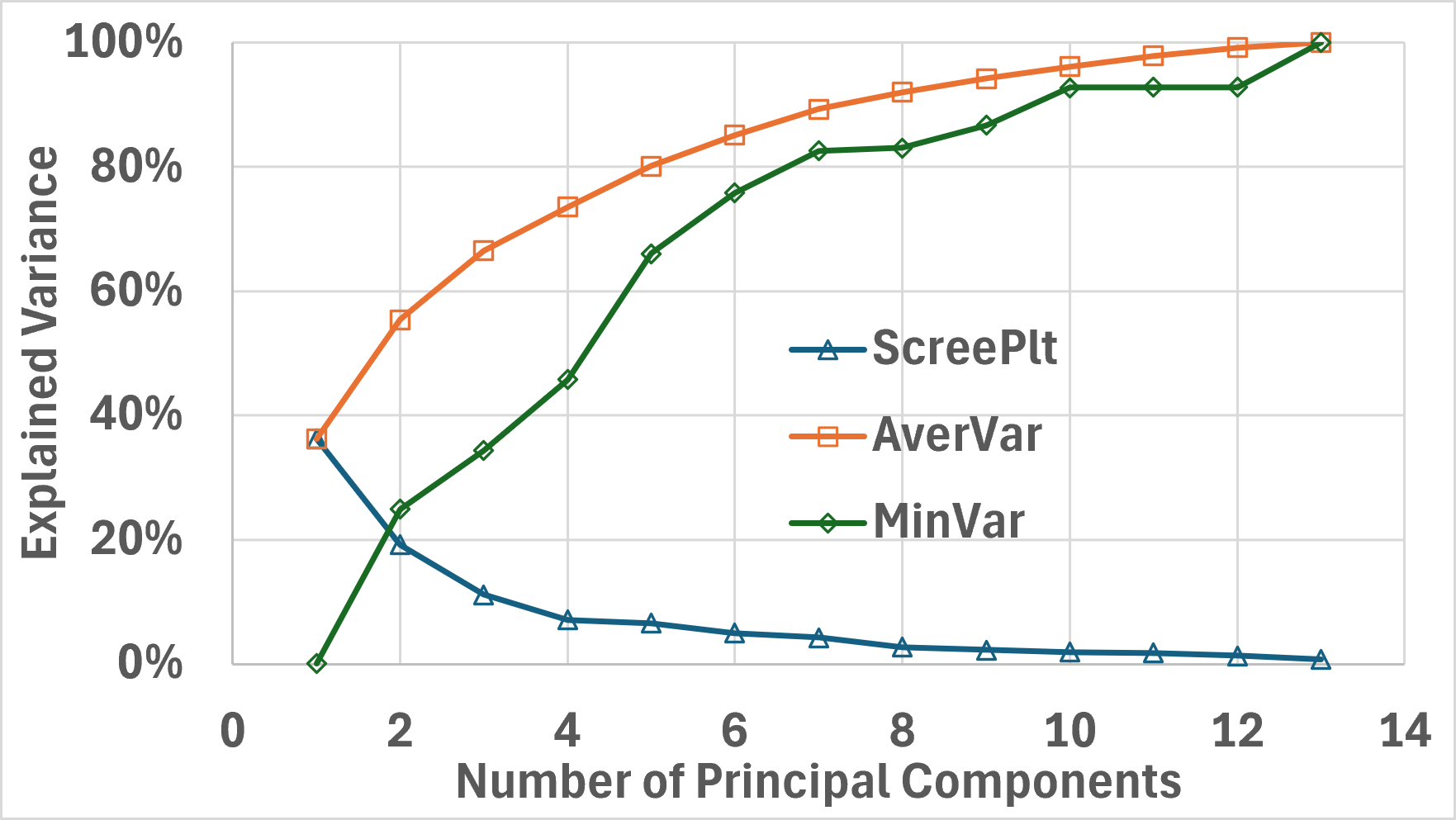}
		\caption{Variances explained by successive principal components for the Wine dataset}
		\label{fig08:minVarWine}
	\end{figure}
	
	\begin{figure}[!htb]
		\centering
		\includegraphics[width=0.75\linewidth]{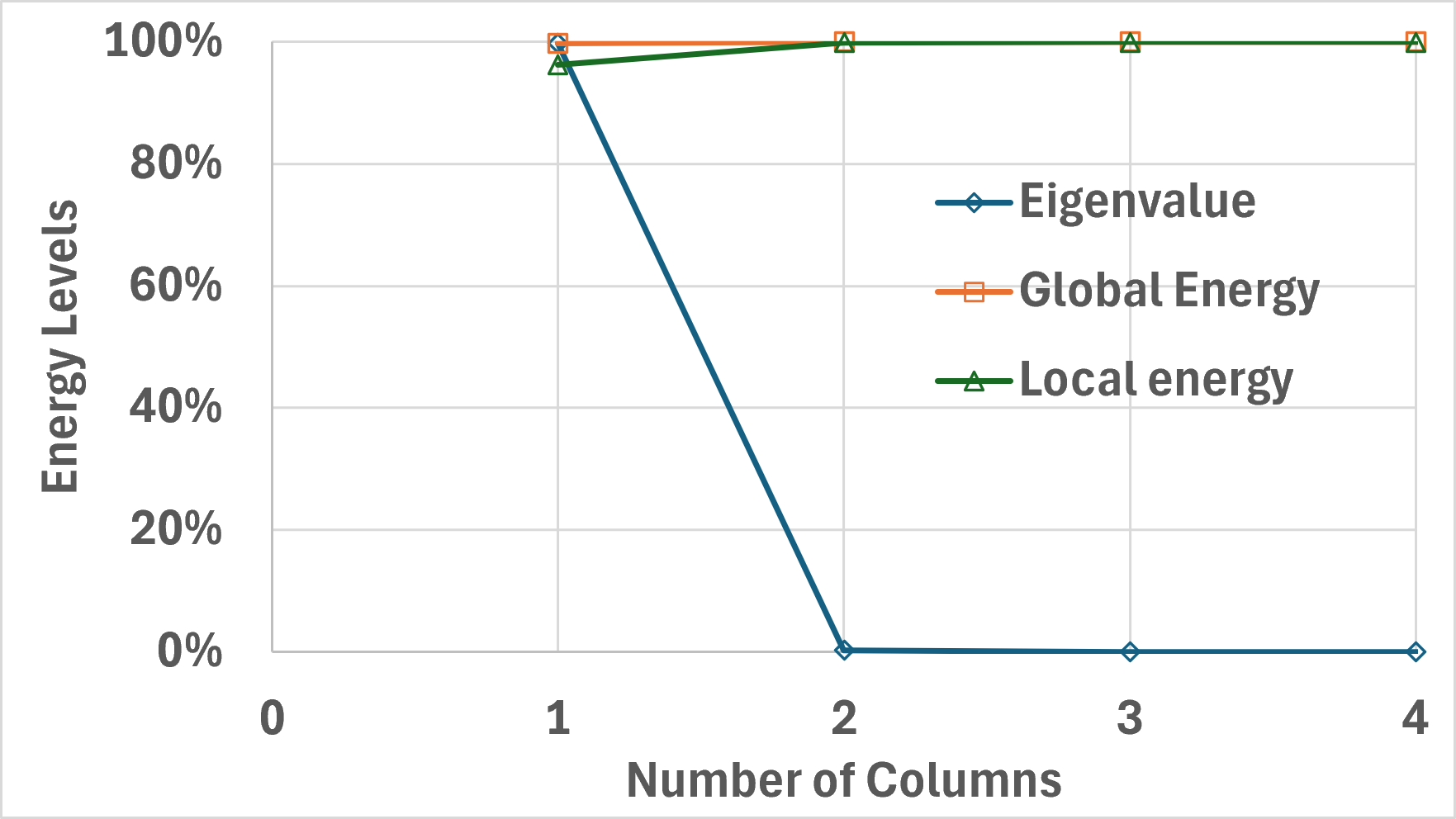}
		\caption{The energy levels shown in the first few columns of the matrix $A^{\prime}=AV$ for the Wine dataset}
		\label{fig09:energyWine}
	\end{figure}
	
	\begin{table}[tbh]
		\centering
		\caption{Different levels of dimensionality reduction for the Wine dataset}\label{tab18:criteriaWine}
		\fontsize{9}{12}\selectfont{
			\begin{tabular}{|c|c|c|c|c|c|c|}\hline
				Criteria&$N_{Glob}$, $N_{Loc50}, \ldots, N_{Loc81}$&$N_{P}$\\ \hline
				No. of Columns&1&5\\
				Eigenvalue&99.79\%&0.00\%\\
				Global energy&99.79\%&100\%\\
				Local energy&96.33\%&99.99\%\\ \hline				
			\end{tabular}
		}
	\end{table}	
	
	\subsection{Example 3: Wine Dataset}
	Another dataset for which dimensionality reduction was performed is the Wine dataset \cite{Wine}. It is a numerical dataset containing 13 numerical attributes and one decision attribute. A dimensionality reduction procedure was applied to the numerical attributes. PCA showed that 5 principal components are needed to represent most of the variance of each of the 13 attributes (Figure \ref{fig08:minVarWine}). On the other hand, SVD showed that only one column in the matrix $A^{\prime}=AV$ is sufficient both to represent 90\% of the average energy of the row vectors and to represent the majority (even over 81\%) of the energy of each row vector (Figure \ref{fig09:energyWine}). The results of the analysis are presented in Table \ref{tab18:criteriaWine}.
	
	\begin{figure}[tbh]
		\centering
		\includegraphics[width=0.75\linewidth]{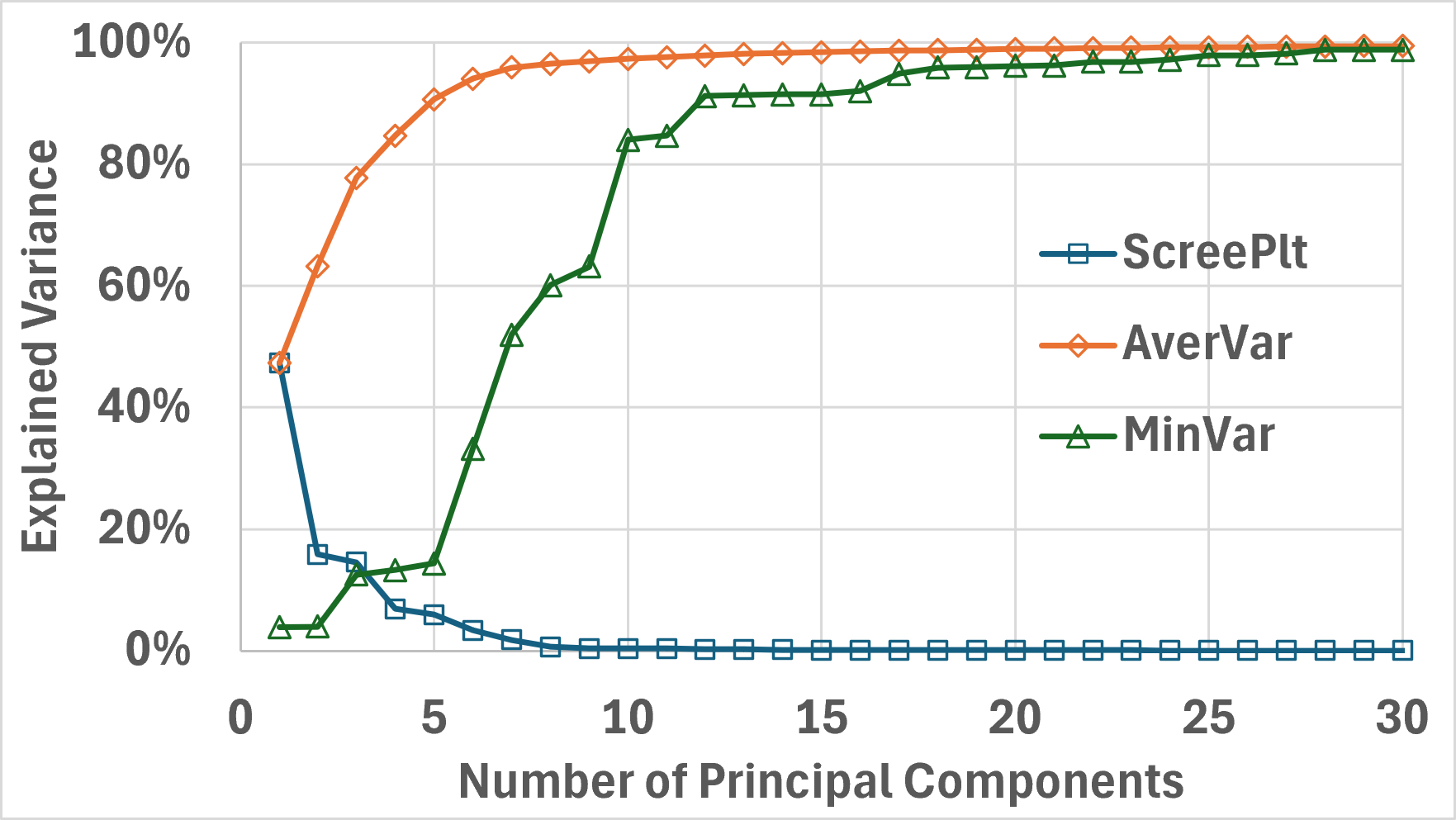}
		\caption{Variation explained by the initial principal components in the Crow Transcriptome Dataset}
		\label{fig10:minVarCrow}
	\end{figure}
	
	\begin{figure}[tbh]
		\centering
		\includegraphics[width=0.75\linewidth]{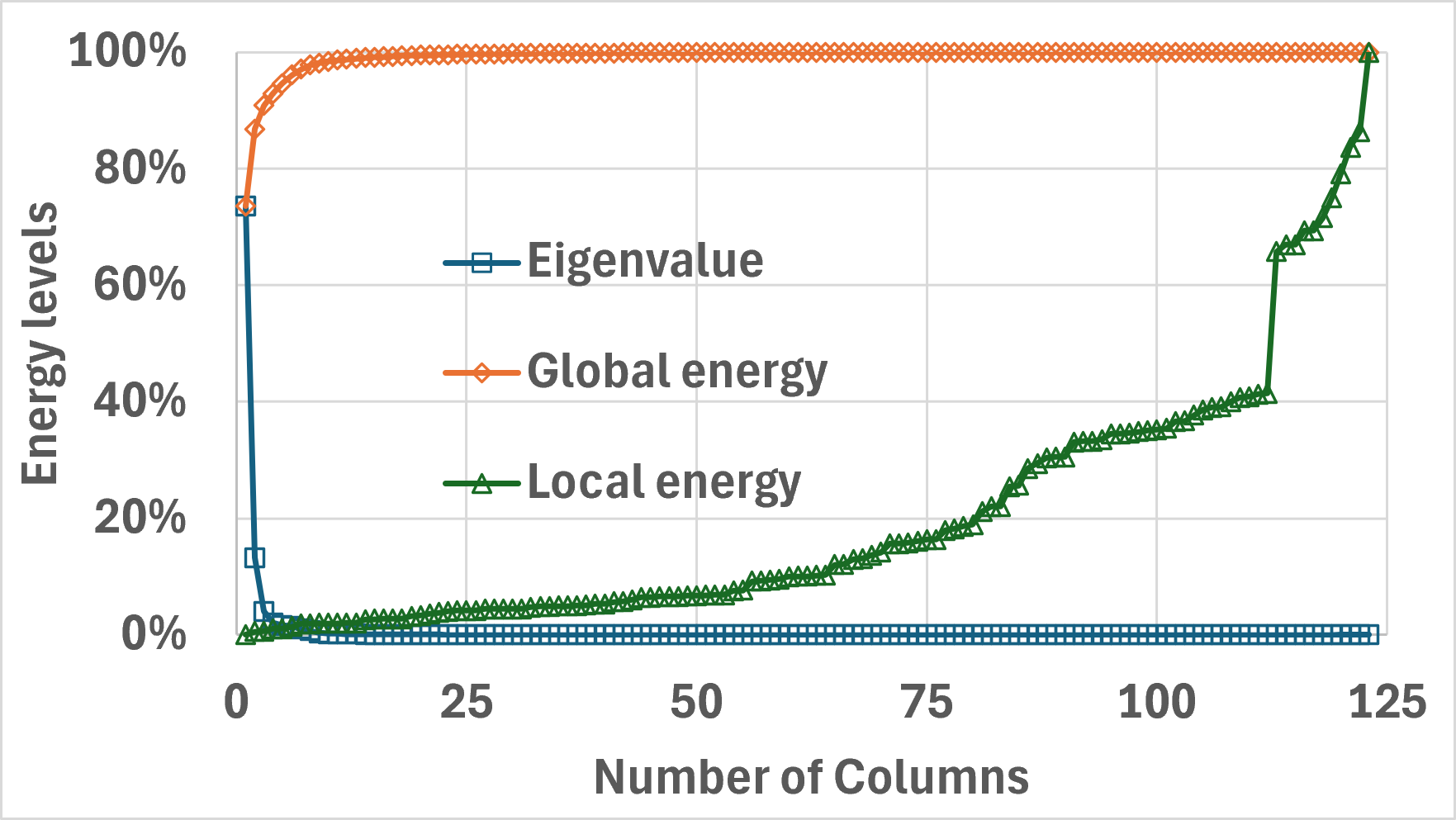}
		\caption{The energy levels represented by the successive columns of the matrix $A^{\prime}=AV$ for the Crow Transcriptome Dataset}\label{fig11:energyCrow}
	\end{figure}
	
	\begin{table}[tbh]
		\centering
		\caption{
			Different levels of dimensionality reduction along with the values of reconstructed energy for the Crow Transcriptome Dataset}\label{tab19:criteriaCrows}
		\fontsize{9}{12}\selectfont{
			\begin{tabular}{|c|c|c|c|c|c|c|}\hline
				Criteria&$N_{1}$&$N_{Glob}$&$N_{P}$&$N_{Loc25}$&$N_{Loc50}$, $N_{Loc64}$&$N_{Loc81}$\\ \hline
				No. of Columns&1&3&7&85&113&121\\
				Eigenvalue&73.52\%&4.03\%&1.02\%&0.00\%&0.00\%&0.00\%\\
				Global energy&73.52\%&90.85\%&97.06\%&99.99\%&99.998\%&99.9997\%\\
				Local energy&0.0039\%&0.67\%&1.93\%&25.68\%&65.74\%&83.69\% \\ \hline
				
			\end{tabular}
		}
	\end{table}	
	
	\subsection{Example 4: Crow Transcriptome Dataset}\label{sec:Crow}
	The next dataset analyzed is a numerical dataset \cite{Poelstra2015a} containing 14,504 row vectors, described in a space of 123 mutually correlated attributes. A total of 336 rows containing only zeros were identified in the dataset. All of these rows were removed from the dataset. After their removal, 14,168 row vectors remained in the dataset. For this dataset, dimensionality reduction was performed, first using PCA and then SVD.
	
	Figure \ref{fig10:minVarCrow} shows the levels of variance explained by various criteria, as determined by PCA, as a function of the number of principal components. A detailed analysis of the data used to create the graph showed that 7 principal components ($N_{P}=7$) are sufficient to represent the majority (over 50\%) of the variance of all 123 random variables (MinVar). With 7 principal components, the average representation of the variance of the original random variables was 95.88\% (AverVar).
	
	Figure \ref{fig11:energyCrow} shows the energy levels reproduced by successive columns of the matrix $A^{\prime}=AV$ for two different criteria. The synthetic results obtained for different levels of dimensionality reduction are presented in Table \ref{tab19:criteriaCrows}. An analysis of these results reveals that:
	\begin{itemize}
		\item 1 column (labeled $N_{1}$) is sufficient to reproduce 73.52\% of the average energy of all row vectors, but the energy of some of the row vectors would be reproduced at a level of only 0.0039\%.
		\item 3 columns ($N_{Glob}$) represent 90.85\% of the average energy of all row vectors. At the same time, the energy of some row vectors will be reproduced at a level of only 0.67\%.
		\item 7 columns (equal to $N_{P}$) are sufficient to reproduce 97.06\% of the average energy of all row vectors. However, the energy of some row vectors would be reproduced at a level of only 1.93\%.
		\item 85 columns ($N_{Loc25}$, more than half) are sufficient to reproduce 25\% of the average energy of all row vectors (i.e., half the length of the row vectors), but the energy of some of them will be reproduced at a level of only 25.68\%.
		\item 113 columns ($N_{Loc50}$) are sufficient to reconstruct most of the energy of all row vectors in the data matrix.
	\end{itemize}
	The final choice of the number of columns in the set $A^{\prime}=AV$ is a trade-off. On the one hand, we would like the number of columns to be as small as possible after reduction. On the other hand, the row vectors after reduction should not be too distorted relative to the original data.
	
	\begin{table}[tbh]
		\centering
		\caption{A comparison of dimensionality reduction methods}\label{tab20:ComparSVDvsPCA}
		\fontsize{9}{12}\selectfont{
			\begin{tabular}{|c|c|c|}\hline
				&SVD&PCA\\ \hline 
				Type of data&Original data&Standardized data\\ \hline
				Input matrix&$A$&$S$\\ \hline
				Directions of the new&Eigenvectors $V$ of the matrix&Eigenvectors  $V$ of the correlation matrix\\
				axes&$A^{T}A$& $R=\frac{1}{n-1}S^{T}S$\\ \hline 
				The essence of projection&Finding the matrix $A^{\prime}=AV$&Finding the matrix $P=SV$\\ \hline
				What will be reduced&The last columns of the matrix $A^{\prime}$&The last columns of the matrix $P$\\ \hline
				&The reduced matrix $A^{\prime}$ should &The reduced matrix $P$ should \\
				Reduction criterion&reproduce most of the energy &reproduce most of the variance \\
				&of each row of the matrix $A$&of each of the random variables $S$\\ \hline
			\end{tabular}
		}
	\end{table}	
	
	\section{Discussion}
	Dimensionality reduction leads to a decrease in the number of data columns while avoiding the loss of information contained in the original data. 		
	This article discusses two different methods of dimensionality reduction: Principal Component Analysis (PCA) and Singular Value Decomposition (SVD).
	In the context of PCA, dimensionality reduction involves discarding those principal components that carry negligible information regarding the variance of the input variables. In other words, dimensionality reduction allows for the effective removal of the portion of the input data's variance that can be considered noise. The literature describes various criteria for determining how many principal components should be discarded. The goal is to retain a set of principal components that enables the reconstruction of the majority of the variance present in the original random variables. 
	Unfortunately, some of these criteria (e.g., the scree plot criterion) can be considered a kind of “scientific folklore.”
	Only the percentage criterion of explained variance is objective, but it also refers to the average variance of all original variables. Achieving a certain minimum average explained variance for the original variables does not guarantee that the variance of every individual variable is represented to a sufficient degree. The average value consists of values that are greater than the average and those that are less than the average. This means that some of the original random variables may have their variance recovered to an unsatisfactory degree. Therefore, a criterion that leads to the reproduction of most of the variance of each single original random variable is important. 
	This criterion was cited and applied in the article.
	
	Dimensionality reduction using SVD should also retain enough columns in the data matrix so that these columns contain most of the information present in the matrix containing the original data. Unfortunately, it is unclear which columns of the matrix appearing in the fundamental SVD equation ($A=U\Sigma{V^T}$) are reduced. The rows of the input matrix $A$ are vectors (points) in a certain space. Instead of the input matrix $A$, its representation should be reduced.
	None of the matrices on the right-hand side of the SVD equation contains complete information about the row vectors of matrix $A$. However, the rows in matrix $A^{\prime}$ , which was formed as the product $AV$, contain the same information as the rows of matrix $A$. The lengths of the row vectors in matrix $A^{\prime}$ are identical to the lengths of the corresponding row vectors in matrix $A$. The angles between the corresponding row vectors of both matrices are also identical. Furthermore, the lengths of the column vectors of matrix $A^{\prime}$  are identical to the singular values contained in matrix $\Sigma$.
	As a result, dimensionality reduction can apply only to the columns of matrix $A^{\prime}$. 
	This issue is described in detail in this article. In particular, rational dimensionality reduction criteria with a geometric interpretation have been proposed. In this context, dimensionality reduction amounts to decreasing the lengths of the row vectors in matrix $A^{\prime}$.
	
	\subsection{The essence of the difference between SVD and PCA}
	The dimensionality reduction methods discussed in this article relate to two different domains.
	Both methods apply to two different domains. Consequently, the type of information that is retained or lost during dimensionality reduction also differs:
	\begin{itemize}
		\item The first type of dimensionality reduction involves reducing the dimensionality of the original data space using SVD. Here, the immediate goal is to preserve as much of the energy of the row vectors as possible and, consequently, to preserve as much of the original length of these vectors as possible.
		\item The second type of dimensionality reduction concerns the dimension of the space of (standardized) random components. In this case, the goal is to preserve as much of the variance of the original random variables as possible.
	\end{itemize}
	In both of these fields, row vectors (the original data or their normalized random components) are described in a standard coordinate system. Both SVD and PCA project the data onto a rotated coordinate system. This projection means that although the row vectors change their coordinates, neither their lengths nor their relative positions change.
	
	Dimensionality reduction involves discarding the rightmost columns in matrices describing data in a rotated coordinate system. The columns that contribute the least information are discarded. In the case of SVD, the coordinates of the row vectors with the lowest energy are discarded. These are the components of the row vectors that contribute the least to the final length of those vectors. In the case of PCA, the components with the lowest variance are discarded. A summary comparison of the two dimensionality reduction methods discussed in this article is presented in Table \ref{tab20:ComparSVDvsPCA}.
	
	\begin{table}[tbh]
		\centering
		\caption{The energy of row vectors at different levels of dimensionality reduction for the Crow Transcriptome Dataset}\label{tab21:quartiles}
		\fontsize{9}{12}\selectfont{
			\begin{tabular}{|c|c|c|c|c|c|c|}\hline
				&$Col_1$&$Col_3$&$Col_7$&$Col_{85}$&$Col_{113}$&$Col_{121}$\\ \hline
				Minimum&0.0039\%&0.67\%&1.93\%&25.68\%&65.74\%&83.69\%\\
				1st Quartile&0.79\%&65.26\%&88.81\%&98.97\%&99.84\%&99.98\%\\
				Mean&11.57\%&75.68\%&87.38\%&97.85\%&99.53\%&100\%\\
				Median&4.26\%&86.23\%&95.82\%&99.70\%&99.95\%&100\%\\
				3rd Quartile&11.05\%&94.20\%&97.81\%&99.87\%&99.98\%&100\%\\
				Maximum&98.89\%&99.73\%&99.74\%&100\%&100\%&100\% \\ \hline				
			\end{tabular}
		}
	\end{table}	
	
	\begin{figure}[tbh]
		\centering
		\includegraphics[width=0.75\linewidth]{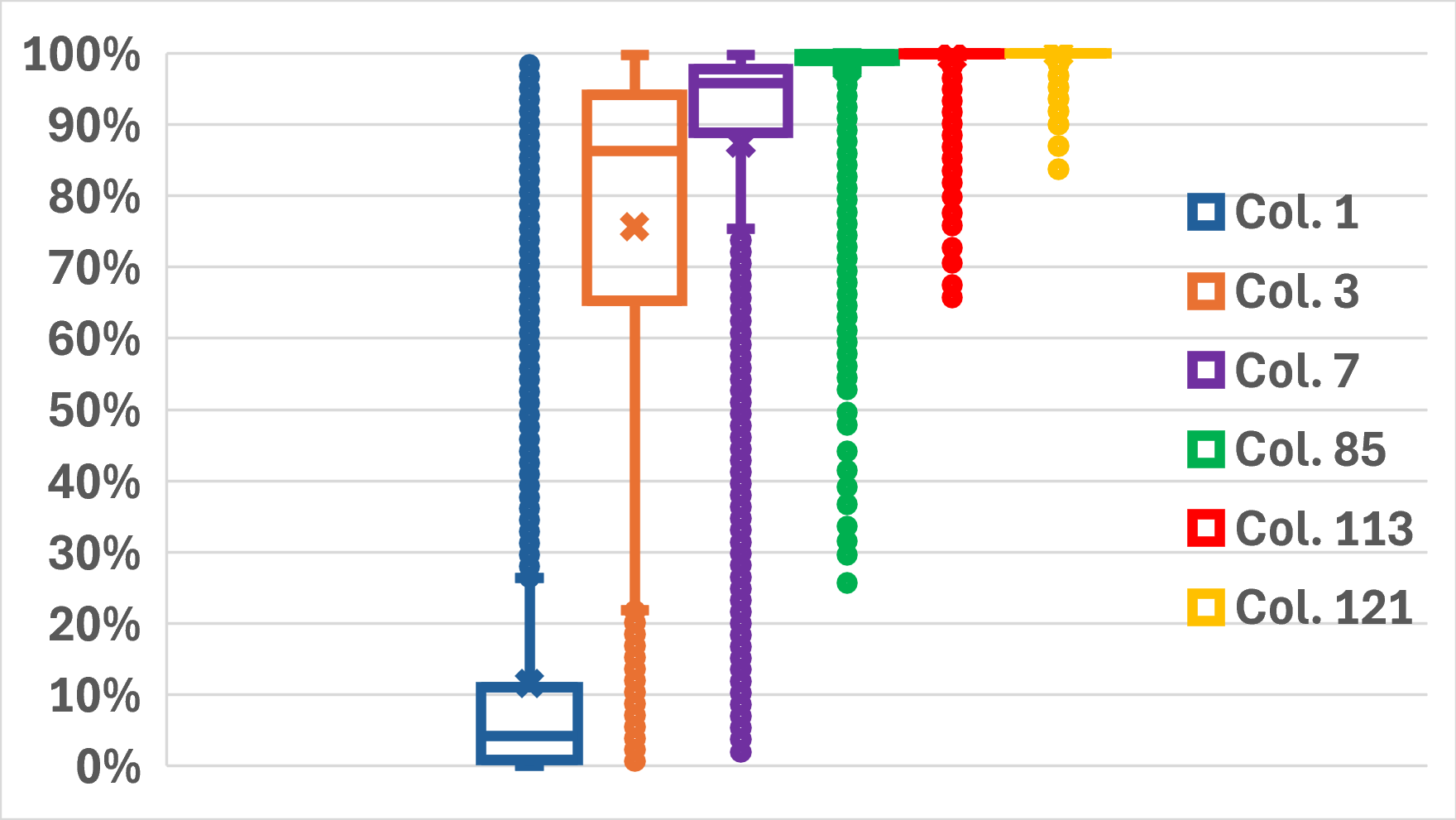}
		\caption{Energy distributions of row vectors at different levels of dimensionality reduction for the Crow Transcriptome Dataset (Table \ref{tab21:quartiles})}
		\label{fig12:quartiles}
	\end{figure}
	
	\begin{table}[tbh]
		\centering
		\caption{Tumber of rows with energy less than 50\% for the Crow Transcriptome Dataset}\label{tab22:50percent}
		\fontsize{9}{12}\selectfont{
			\begin{tabular}{|c|c|c|c|c|c|c|}\hline
				&$Col_1$&$Col_3$&$Col_7$&$Col_{85}$&$Col_{113}$&$Col_{121}$ \\ \hline
				No. of rows with energy < 50\%&13242&2292&1048&31&0&0\\
				\% of rows with energy < 50\%&93.46\%&16.18\%&7.40\%&0.22\%&0\%&0\%\\
				\% of rows with energy > 50\%&6.54\%&83.82\%&92.60\%&99.78\%&100\%&100\% \\ \hline
			\end{tabular}
		}
	\end{table}	
	
	\begin{table}[tbh]
		\centering
		\caption{Number of rows with energy less than 25\% for the Crow Transcriptome Dataset}\label{tab23:25percent}
		\fontsize{9}{12}\selectfont{
			\begin{tabular}{|c|c|c|c|c|c|c|}\hline
				&$Col_1$&$Col_3$&$Col_7$&$Col_{85}$&$Col_{113}$&$Col_{121}$ \\ \hline
				No. of rows with energy < 25\%&12383&995&538&0&0&0\\
				\% of rows with energy < 25\%&87.40\%&7.02\%&3.80\%&0\%&0\%&0\%\\
				\% of rows with energy > 25\%&12.60\%&92.98\%&96.20\%&100\%&100\%&100\% \\ \hline
		\end{tabular}		}
	\end{table}	
	
	\subsection{Dimensionality reduction – between conservatism and liberalism}
	The goal of dimensionality reduction in data analysis is to reduce the size of the space in which we analyze the data. During data reduction, a certain trade-off is accepted, the cost of which is the loss of some of the information contained in the data. It is important that this cost not be too high. After reduction, the data should still contain most of the original information.
	
	The example shown in subsection \ref{sec:Crow} demonstrates that the final decision regarding the level of dimensionality reduction is not obvious. Based on Table \ref{tab19:criteriaCrows}, it can be concluded that adopting a local criterion at the 50\% energy level (113 columns) or even the 25\% energy level (85 columns) is most likely too conservative. On the other hand, the global criterion (3 columns) may be too liberal.
	
	Assuming that the global dimensionality reduction criterion has been met, the average level of energy representation by the row vectors looks promising. This level amounts to as much as 90.85\% of the original energy or 95.32\% of their length. However, the energy of some rows will be represented by only 0.67\%. This means that only 8.19\% of their length will be reconstructed.
	
	If, in a large dataset, only a few row vectors were underrepresented, and the energy of the remaining row vectors were reproduced for the most part (more than 50\%), then such a reduction would be acceptable. Unfortunately, the local criterion does not indicate how many row vectors have an insufficient level of reconstructed energy. Therefore, further analysis is necessary.
	
	Table \ref{tab21:quartiles} shows the distributions of row vector energies, broken down by quartiles, for different levels of dimensionality reduction. The same results are presented graphically in Figure \ref{fig12:quartiles}. Upon further analysis of the case of the global dimensionality reduction criterion (3 columns) and consideration of the result for the first quartile, it can be observed that 75\% of the row vectors have energy greater than 65.26\%. Among the 25\% of vectors with energy lower than 65.26\%, a certain proportion will consist of vectors with energy less than 50\%. Their exact number remains unknown.
	
	It may be easier to answer the question about an acceptable level of dimensionality reduction once it is known how many row vectors do not meet the local reduction criterion at the 50\% level (70.7\% of the length).  Table \ref{tab22:50percent} shows the distribution of the number of row vectors with energy less than 50\% for various dimensionality reduction criteria. It can be observed that when reducing to three columns, 2,292 row vectors in the matrix $A^{\prime}=AV$ will have energy below 50\%. This represents 16.18\% of all row vectors. At the same time, for 83.82\% of the row vectors, the energy level will be greater than 50\%.
	
	An even more liberal approach would suggest considering the majority of the row vector lengths as a criterion for dimensionality reduction. The majority of the row vector lengths refers to more than 50\% of their lengths, or more than 25\% of their energy.
	Table \ref{tab23:25percent} shows the distribution of the number of rows with energy less than 25\% for different numbers of columns after dimensionality reduction. It can be seen that when reduced to three columns, only 995 rows in the matrix $A^{\prime}=AV$ will have energy less than 25\%. This represents 7.02\% of all rows. At the same time, for 92.98\% of the rows, the energy level will be greater than 25\%; that is, after dimensionality reduction, more than 92.98\% of the rows will retain most of their original length.
	
	If this solution to the problem is too liberal, the number of columns in matrix $A^{\prime}$ can be increased. For example, with seven columns, the percentage of row vectors with energy less than 50\% will decrease to 7.4\% (Table 22), while the percentage of row vectors with a length less than 50\% will decrease to 3.8\% (Table 23).
	
	The analysis presented here shows that relaxing the dimensionality reduction criteria in SVD would significantly reduce the size of the data space without causing excessive loss of information contained in the original data.
	
	The above remarks regarding conservatism and liberalism apply to SVD but do not apply to PCA. Dimensionality reduction in SVD should be accompanied by the preservation of the energy (length) of most row vectors. For large datasets, a liberal approach may be acceptable in SVD. This approach achieves greater dimensionality reduction at the cost of losing information contained in a small number of the original row vectors.
	On the other hand, the goal of dimensionality reduction in PCA is for the principal components to represent most of the variance of each of the original random variables. In this case, a liberal approach would not lead to a reduction in the information contained in individual row vectors, but rather to a loss of information regarding the variance of entire column vectors contained in the set of original variables. For this reason, liberalism is not desirable in PCA, and the criterion requiring that the principal components represent most of the variance of each of the original variables is not a liberal approach, but a conservative one.
	
	\section{Conclusions}
	This article presents two linear methods of dimensionality reduction: Principal Component Analysis (PCA) and Singular Value Decomposition (SVD). The first part of the article presents the preliminaries, discussing certain specific issues useful for presenting dimensionality reduction. In particular, attention is drawn to the interpretation of the columns of the matrix containing the input data as attributes, and the rows of that matrix as objects. It was noted that both attributes and objects can be viewed as vectors for which one can measure the length or examine the angles between them. To make this possible, certain basic geometric concepts useful in the remainder of the article were defined, including the scalar product and the Euclidean norm, as well as the Pythagorean theorem. Since dimensionality reduction (in both SVD and PCA) takes place in the space of rotated row vectors, the rotation of the coordinate system—which is necessary for this purpose—is also described. Next, the useful concept of vector energy is defined. Using this concept, the Pythagorean theorem is reformulated.
	
	The issues presented above provide the geometric context in which dimensionality reduction algorithms are discussed, first in PCA and then in SVD. It was also shown that PCA is a special case of SVD. Since in both cases (PCA and SVD) dimensionality reduction is identical to the reduction of the lengths of row vectors, it can be concluded that the dimensionality reduction procedure is also a geometric procedure.
	
	An important problem to be solved was finding appropriate criteria that would allow for accurate decisions regarding a satisfactory level of dimensionality reduction. In the case of PCA analysis, it was assumed that, after reduction, the principal components representing the majority (over 50%) of the variance of each of the individual original random variables would remain. 
	With regard to SVD, it was shown that the percentage criterion for eigenvalues is equivalent to the criterion of the average energy of the row vectors in the data matrix.
	A complementary criterion was also proposed, which refers to the minimum representation of the energy of individual row vectors in the data matrix. The first criterion was called the global criterion, and the second—the local criterion.
	
	To illustrate the technical aspects, examples of dimensionality reduction were presented for both the PCA and SVD methods, using four datasets. The examples presented helped identify certain potential problems that may arise in connection with dimensionality reduction. Since the first of these problems may be a lack of understanding of the significant differences between the PCA and SVD methods, these differences have been clearly highlighted, noting that the most important difference lies in the domains in which these two methods operate. The SVD method operates in the domain of attributes, while the PCA method operates in the domain of the random components of those attributes.
	
	The last of the analyzed examples indicated that potential difficulties may arise when using the SVD method in making decisions regarding the degree of dimensionality reduction. This problem can occur when using both global and local criteria for dimensionality reduction. It was noted that when using a global criterion, significant dimensionality reduction may be accompanied by excessive loss of information contained in the dataset. Therefore, this criterion may be too liberal. On the other hand, when using a local dimensionality reduction criterion, the loss of information contained in the data may be relatively small, but it may lead to insufficient dimensionality reduction. This means that a local dimensionality reduction criterion may be too conservative. It has also been noted that a trade-off between a liberal and a conservative criterion may exist in the form of an intermediate criterion. The result of this trade-off may be an acceptable reduction in dimensionality at an acceptable cost consisting of the loss of information contained in a small number of row vectors in the data matrix.
	
	\section*{Acknowledgments}
	While writing this article, the author used several AI-based tools. DeepL Translator was primarily used to translate from Polish to English. In the rare instances where there were doubts about the quality of the translation, the results were compared with those from Google Translate, and in a few cases, also with ChatGPT. ChatGPT was also used to generate bibliographic descriptions for some entries in the reference list in BibTeX format.
	
	\bibliographystyle{IEEEtran}
	\bibliography{dimRed}
	
\end{document}